\documentclass{article}

\usepackage{microtype}
\usepackage{graphicx}
\usepackage{subcaption}
\usepackage{booktabs} % for professional tables

\usepackage{hyperref}
\usepackage{wrapfig}
\usepackage{enumitem}
\usepackage{fontawesome5}
\usepackage[preprint]{icml2027}

\usepackage{amsmath}
\usepackage{amssymb}
\usepackage{mathtools}
\usepackage{amsthm}

\usepackage[capitalize,noabbrev]{cleveref}

\theoremstyle{plain}

\theoremstyle{definition}

\theoremstyle{remark}

\usepackage[textsize=tiny]{todonotes}

\icmltitlerunning{ DiffraCSP: Asynchronous Dual-Stream Crystal Flows}

\begin{document}

% \twocolumn[
%   \icmltitle{Crystalla: Efficient Denoising for De Novo Crystal Generation\\
%              and Structure Solution from Powder Diffraction}
\twocolumn[
\icmltitle{ DiffraCSP: Asynchronous Dual-Stream Flows \\ for Crystal Generation and Diffraction Inversion}

  % It is OKAY to include author information, even for blind submissions: the
  % style file will automatically remove it for you unless you've provided
  % the [accepted] option to the icml2027 package.

  % List of affiliations: The first argument should be a (short) identifier you
  % will use later to specify author affiliations Academic affiliations
  % should list Department, University, City, Region, Country Industry
  % affiliations should list Company, City, Region, Country

  % You can specify symbols, otherwise they are numbered in order. Ideally, you
  % should not use this facility. Affiliations will be numbered in order of
  % appearance and this is the preferred way.
  \icmlsetsymbol{corr}{\textdagger}
  \icmlsetsymbol{fqmark}{4}
  \begin{icmlauthorlist}
  
    \icmlauthor{Hanyu Gao}{casia,ucas,fqmark}
    \icmlauthor{Bin Cao}{hkust,corr}
    \icmlauthor{Chenlin Chai}{fq}
    \icmlauthor{Qiang Liu}{casia,corr}
    %\icmlauthor{Firstname4 Lastname4}{sch}
    %\icmlauthor{}{sch}
    % \icmlauthor{Firstname8 Lastname8}{sch}
    % \icmlauthor{Firstname8 Lastname8}{yyy,comp}
    %\icmlauthor{}{sch}
    %\icmlauthor{}{sch}
  \end{icmlauthorlist}

  \icmlaffiliation{casia}{New Laboratory of Pattern Recognition (NLPR),
      Institute of Automation, Chinese Academy of Sciences (CASIA), Beijing, China}
  \icmlaffiliation{ucas}{School of Advanced Interdisciplinary Sciences,
      University of Chinese Academy of Sciences, Beijing, China}
  \icmlaffiliation{hkust}{GMKL of Materials Informatics, The Hong Kong University of Science and Technology (Guangzhou), Guangzhou, China}
  \icmlaffiliation{fq}{FieldQuantum Research Institute \& Frontier Research Institute, Beijing, China}
  %\icmlaffiliation{fqfri}{FieldQuantum Frontier Research Institute, Beijing, China}
  % \icmlaffiliation{sch}{School of ZZZ, Institute of WWW, Location, Country}

  % \icmlcorrespondingauthor{Firstname1 Lastname1}{first1.last1@xxx.edu}
  % \icmlcorrespondingauthor{Firstname2 Lastname2}{first2.last2@www.uk}
  \icmlcorrespondingauthor{Bin Cao}{\href{mailto:bincao@hkust-gz.edu.cn}{bincao@hkust-gz.edu.cn}}
  \icmlcorrespondingauthor{Qiang Liu}{\href{qiang.liu@nlpr.ia.ac.cn}{qiang.liu@nlpr.ia.ac.cn}}
  % You may provide any keywords that you find helpful for describing your
  % paper; these are used to populate the "keywords" metadata in the PDF but
  % will not be shown in the document
  \icmlkeywords{Machine Learning, ICML}

  \vskip 0.3in
]

% this must go after the closing bracket ] following \twocolumn[ ...

% This command actually creates the footnote in the first column listing the
% affiliations and the copyright notice. The command takes one argument, which
% is text to display at the start of the footnote. The \icmlEqualContribution
% command is standard text for equal contribution. Remove it (just {}) if you
% do not need this facility.

% Use ONE of the following lines. DO NOT remove the command.
% If you have no special notice, KEEP empty braces:
\printAffiliationsAndNotice{\textsuperscript{\textdagger}Corresponding authors.\ }  % no special notice (required even if empty)
% Or, if applicable, use the standard equal contribution text:
%\printAffiliationsAndNotice{\icmlEqualContribution}

\begin{abstract}
\emph{De novo} crystal generation asks which structures \emph{could form}, yet materials discovery often demands knowing which structure \emph{actually formed}. We present DiffraCSP, a continuous-flow framework that unifies \emph{de novo} generation with diffraction-based structure determination. Its dual-stream Transformer reconstructs 3D crystal structures directly from full 1D powder X-ray diffraction (PXRD) profiles and compositional constraints, without prior indexing or space-group assignment. On PXRD-Bench profiles with known element counts and unseen structural prototypes, DiffraCSP recovers 51.46\% of structures within 20 candidates, compared with 11.12\% for a composition-only model and 35.89\% for the strongest PXRD baseline. Without PXRD, the same model generates 1,000 crystals \emph{de novo} on MP-20 in 6.4 seconds, with 42.68\% satisfying all three criteria of stability, uniqueness, and novelty. DiffraCSP thus bridges predictive and experimental materials discovery by proposing novel structures before synthesis and revealing unknown structures after synthesis. \,\href{https://github.com/Licht0812/DiffraCSP}{\mbox{\faGithub\,Code}}
%\,\href{https://anonymous.4open.science/r/DiffraCSP-585C/}{\mbox{\faGithub\,Anonymous code}}
\end{abstract}

\section{Introduction}
\label{sec:intro}

We can discover a material before we know its structure, or predict a structure before we know how to make the material. An observation leads us to ask, \emph{What arrangement of atoms explains this sample's unexpected behavior?} A prediction leads us to ask, \emph{Can we synthesize this crystal?} We reassert the importance of the first question and unify both paths to discovery. When researchers cooled a nickel alloy, its resistance dropped unexpectedly near 12~K. Suspecting that traces of carbon had allowed a new compound to form, they deliberately added carbon. This time, the resistance fell to zero~\cite{nagarajan1994bulk}. X-ray diffraction later showed that carbon occupied regular sites in the layered structure of a new family of borocarbide superconductors~\cite{siegrist1994crystal,cava1994superconductivity}.

% Powder X-ray diffraction (PXRD) is widely used to characterize crystalline solids~\cite{dinnebier2008powder,young1993rietveld}. Conventional workflows identify phases by matching measured profiles against reference patterns~\cite{cao2025xqueryer,cao2025simxrd} or decomposing multiphase mixtures~\cite{gao2026xdecomposer,cao2026ganjiang}. Subsequent analysis often employs Rietveld refinement~\cite{rietveld1969profile}, Pawley or Le Bail fitting~\cite{pawley1981unit,lebail1988ab}, or expectation maximization~\cite{cao2026wpem}. However, when a newly synthesized compound lacks a known structural analogue, database matching alone cannot determine its atomic structure. PXRD-based crystal structure prediction (PXRD-CSP) addresses this gap by recovering the atomic structure directly from the measured profile~\cite{woo2026pxrdbench}. Complementarily, \emph{de novo} generation (DNG) aims to propose stable crystal structures prior to synthesis~\cite{jain2013commentary,merchant2023scaling,li2025materials}.

\begin{figure}[!htbp]
    \centering
    \includegraphics[width=\columnwidth]{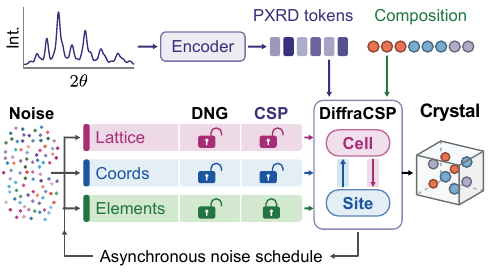}
    \caption{\textbf{Overview of DiffraCSP}. A shared dual-stream TDiT couples cell and site representations under an asynchronous noise schedule. DNG jointly generates the lattice metric, fractional coordinates, and element types from Gaussian noise. PXRD-conditioned CSP keeps element types fixed. Open and closed locks denote updated and fixed variables, respectively. }
    \label{fig:overview}
\end{figure}

Today, autonomous laboratories routinely use powder X-ray diffraction (PXRD) to identify known crystalline phases~\citep{cao2025xqueryer,cao2025simxrd,cao2026wpem} and disentangle multiphase mixtures~\citep{gao2026xdecomposer,cao2026ganjiang}. Yet the diffraction patterns with the greatest potential for discovery may be precisely those that match no known reference~\citep{banko2021deep,karlsen2026importance}. Interpreting such patterns requires solving an inverse problem: reconstructing three-dimensional crystal structures from one-dimensional diffraction profiles. PXRD-based crystal structure prediction (PXRD-CSP) addresses this problem by generating candidate structures consistent with real observations~\citep{li2025pxrdgen,woo2026pxrdbench}.

Meanwhile, advances in \emph{de novo} generation (DNG), exemplified by MatterGen~\citep{zeni2025mattergen} and MatterGen2~\citep{zugner2026mattergen2}, have expanded our ability to explore which crystal structures \emph{could form}~\citep{jain2013commentary,merchant2023scaling,li2025materials}. A fundamental gap, however, separates theoretical predictions from experimental outcomes. Computational approximations can misrank competing structures of the same composition~\citep{wang2021framework}, while kinetic barriers can favor %the formation of 
metastable phases~\citep{bianchini2020interplay}. PXRD-CSP uncovers novel structures that \emph{actually formed} in experiments.

Despite their distinct objectives, PXRD-CSP and DNG share a common physical foundation: the coupling between global lattice geometry and local atomic coordination. Uniformly contracting a unit cell at fixed fractional coordinates shortens all interatomic distances~\citep{jiao2023diffcsp}, while the minimum physically plausible separation between atoms depends on their chemical identities~\citep{lu2021airss}. These geometric and chemical constraints narrow the space of plausible structures in \emph{de novo} generation~\citep{xie2022cdvae} and help resolve structural ambiguities arising from overlapping diffraction peaks~\citep{grosse1997powder,li2025pxrdgen}. This shared physical foundation motivates a unified approach to PXRD-CSP and DNG.

We propose \textbf{DiffraCSP}, a continuous-flow framework for PXRD-CSP and DNG, as illustrated in Figure~\ref{fig:overview}. Both tasks share a rotation-invariant representation comprising logarithmic lattice metrics, periodic fractional coordinates, and normalized subatomic element embeddings. Its denoiser, \textbf{Twinnite-DiT (TDiT)}, aggregates site features into cell tokens and propagates updated cell context to sites via cross-attention. At high noise, learned monotonic gates suppress unreliable geometric cues, including periodic 3D Gaussian overlaps. For DNG, channel-specific M\"obius transformations define an asynchronous schedule where noise decays earlier for elements and lattice metrics than for fractional coordinates. For PXRD-CSP with unknown stoichiometry, DiffraCSP first infers element counts from the diffraction profile, element set, and $N$; given observed or inferred counts, it fixes elements and conditions geometric denoising on encoded PXRD tokens. We make four contributions.
\begin{itemize}[leftmargin=0.5em, itemsep=-1pt, topsep=-1pt, parsep=0pt, partopsep=0pt]
    \item \textbf{Unifying paths to discovery.} We introduce DiffraCSP, a unified generative framework bridging predictive and experimental discovery by proposing novel crystals before synthesis and uncovering unknown ones after synthesis.
    \item \textbf{Geometry-aware backbone.} We propose TDiT, an asymmetric dual-stream Transformer propagating pairwise geometric information between cell and site representations. Closed-form periodic Gaussian overlaps capture element-dependent steric interactions, while noise gating suppresses unreliable cues during early denoising.
    \item \textbf{Asynchronous denoising.} We introduce a M\"obius noise schedule that prioritizes chemical identity and lattice scale over fine-grained atomic positions, complemented by trajectory-consistent stochastic sampling.
    \item \textbf{Generalization and speed.} On MP-20, DiffraCSP is Pareto-optimal for \emph{de novo} generation, sampling fastest and ranking second in S.U.N.\ behind Crystalite. For PXRD-CSP, it achieves state-of-the-art Top-20 recovery (42.21\% vs.\ 13.86\% for Bragglite) on unseen PXRD-Bench prototypes with unknown element counts.
\end{itemize}

\section{Related Work}
\label{sec:related}
% Progress toward unified crystal generation and structure determination rests on linking composition to geometry in DNG, constraining structures from diffraction in PXRD-CSP, and modeling continuous and discrete variables with generative flows.

\paragraph{The PXRD CSP.}
Machine learning for PXRD analysis traditionally targets symmetry classification~\citep{park2017classification,vecsei2019neural,cao2025simxrd}, structure identification~\citep{chen2024crystal,cao2025xqueryer}, multiphase analysis~\citep{szymanski2021probabilistic,gao2026xdecomposer}, and Rietveld refinement~\citep{ozaki2020automated}. Generative approaches reconstruct unknown structures from experimental PXRDs, enabling the discovery of novel crystals that form serendipitously during synthesis. 

Crystalyze~\citep{riesel2024crystalyze} learns latent diffraction representations, while PXRDnet~\citep{guo2025pxrdnet} optimizes latent codes under diffraction and compositional constraints. DiffractGPT~\citep{choudhary2025diffractgpt} generates structures autoregressively, whereas XtalNet~\citep{lai2025xtalnet}, PXRDGen~\citep{li2025pxrdgen}, RealPXRD-Solver~\citep{li2026realpxrd}, and XRDiff~\citep{segal2026xrdiff} combine diffraction encoders with graph generators. Bragglite~\citep{woo2026pxrdbench} prepends global peak-embedding tokens.
Rather than deriving stoichiometry from predicted site labels, DiffraCSP infers \emph{how many} atoms of each element are present from PXRD before predicting \emph{where} they sit. Cell and site tokens independently query overlapping patches of the full profile without fitting individual reflections. In DNG, the same backbone jointly generates composition and geometry.

\paragraph{The \emph{de novo} CSP}
\emph{De novo} crystal structure prediction enables the high-throughput generation of candidate structures by learning suitable crystal representations and approximating the underlying distribution of structures~\citep{li2025materials,merchant2023scaling,cao2026beyond}. CDVAE~\citep{xie2022cdvae} sequentially generates lattice, composition, and atomic sites, whereas DiffCSP~\citep{jiao2023diffcsp} and MatterGen~\citep{zeni2025mattergen} adopt joint equivariant diffusion, and FlowMM~\citep{miller2024flowmm} uses Riemannian flow matching. Recent Transformers explore latent representations in ADiT~\citep{joshi2025adit}, single-stream modeling in CrystalDiT~\citep{yi2025crystaldit}, geometric attention biases in Crystalite~\citep{veljkovic2026crystalite}, and scalable joint generation in MatterGen2~\citep{zugner2026mattergen2}. Prior work has paid limited attention to how local packing constrains global lattice geometry during denoising. DiffraCSP explicitly models this coupling through periodic overlaps of element-adaptive 3D Gaussians~\citep{kerbl20233d} and bidirectional attention between cell and site streams. A physics-guided asynchronous schedule further allows chemistry and lattice geometry to guide atomic placement.

\paragraph{Continuous and Discrete Generation.}
Flow Matching~\citep{lipman2023flow} and Stochastic Interpolants~\citep{albergo2025stochastic} formulate generative transport along continuous probability paths. DiT~\citep{peebles2023scalable} and MM-DiT~\citep{esser2024scaling} parameterize denoising with single-stream and multimodal Transformers, respectively, while EDM~\citep{karras2022elucidating} introduces noise-dependent preconditioning. Discrete Flow Matching~\citep{gat2024discrete} and masked diffusion~\citep{sahoo2024simple} extend generative modeling to categorical sequences via iterative unmasking. DiffraCSP builds on a continuous flow under a physics-guided asynchronous M\"obius schedule, incorporating masked diffusion to infer element counts that condition joint denoising of the lattice metric and fractional coordinates in unknown-stoichiometry PXRD-CSP.

% In summary, DiffraCSP unifies \emph{de novo} crystal generation and PXRD-based structure determination within a single continuous-flow framework integrating asymmetric cell--site interactions, physics-guided asynchronous denoising, and full-profile diffraction conditioning.

\section{Preliminary}
\label{sec:prelim}

\subsection{Crystal Representation}
\label{sec:prelim-rep}

We represent a crystal with $N$ atoms in its Niggli-reduced primitive cell~\cite{niggli1928krystallographische} as $\mathcal{C}=(\mathbf{L},\mathbf{f},\mathbf{A})$~\cite{li2025materials}. The rows of $\mathbf{L}\in\mathbb{R}^{3\times3}$ are the lattice vectors. Each site is described by its fractional coordinates in $\mathbf{f}\in[0,1)^{N\times3}$ and a one-hot element label in $\mathbf{A}\in\{0,1\}^{N\times Z}$, where $Z$ is the number of supported elements. The lattice metric $\mathbf{G}=\mathbf{L}\mathbf{L}^{\top}$ is invariant to global rotations. We obtain the lattice encoding $\mathbf y$ and element embeddings $\mathbf e$ as
\begin{equation}
  \mathbf{y}=\mathcal{T}\!\left(\operatorname{svec}\!\left(\log(N^{-2/3}\mathbf{G})\right)\right),
  \quad \mathbf{e}=\mathbf{A}\mathbf{P},
  \label{eq:crystal-state}
\end{equation}
where $\operatorname{svec}$ is an isometric vectorization, $\mathcal{T}$ standardizes and rescales its six components, and $\mathbf{P}\in\mathbb{R}^{Z\times d_e}$ is a fixed codebook of unit-norm element embeddings derived from subatomic features~\cite{veljkovic2026crystalite}. Each $\mathbf{y}\in\mathbb{R}^6$ decodes to a positive-definite metric, and each site coordinate $\mathbf{f}_i$ lies on the torus $\mathbb{T}^3$ \mbox{(see Appendix~\ref{app:crystal-state})}.

% We represent a crystal with $N$ atoms in its Niggli-reduced primitive cell~\cite{niggli1928krystallographische} as $\mathcal{C}=(\mathbf{L},\mathbf{f},\mathbf{A})$~\cite{li2025materials}. The rows of $\mathbf{L}\in\mathbb{R}^{3\times3}$ are the lattice vectors. Each site is described by its fractional coordinates in $\mathbf{f}\in[0,1)^{N\times3}$ and a one-hot species label in $\mathbf{A}\in\{0,1\}^{N\times Z}$, where $Z$ is the number of supported elements. The cell metric $\mathbf{G}=\mathbf{L}\mathbf{L}^{\top}$ is invariant to global rotations. We encode the cell and species as
% \begin{equation}
%   \mathbf{y}=\mathcal{T}\!\left(\operatorname{svec}\!\left(\log(N^{-2/3}\mathbf{G})\right)\right),
%   \quad \mathbf{e}=\mathbf{A}\mathbf{P},
%   \label{eq:crystal-state}
% \end{equation}
% where $\operatorname{svec}$ is an isometric vectorization, $\mathcal{T}$ standardizes and rescales its six components, and $\mathbf{P}\in\mathbb{R}^{Z\times d_e}$ is a fixed codebook of unit-norm subatomic embeddings~\cite{veljkovic2026crystalite}. Each $\mathbf{y}\in\mathbb{R}^6$ decodes to a positive-definite metric, and each site coordinate $\mathbf{f}_i$ lies on the torus $\mathbb{T}^3$ (see Appendix~\ref{app:crystal-state}).

\subsection{Problem Definition}
\label{sec:prelim-problem}

For \emph{de novo} CSP, we draw $N$ from the empirical training distribution and jointly sample the encoded lattice metric, fractional coordinates, and element embeddings.
% \begin{equation}
%   N\sim p_{\mathrm{data}}(N),\quad
%   (\mathbf{y},\mathbf{f},\mathbf{e})\sim p_\theta(\cdot\mid N).
%   \label{eq:dng}
% \end{equation}

For PXRD-CSP~\cite{woo2026pxrdbench}, the input $\mathbf{I}\in\mathbb{R}_{\geq 0}^{B}$ records normalized diffraction intensities at $B$ scattering angles $2\theta$~\cite{dinnebier2008powder,cao2025simxrd}. Given the element counts $\mathbf{c}\in\mathbb{Z}_{\geq0}^{Z}$, we fix the element label at each site and sample the geometry.
\begin{equation}
  (\mathbf{y},\mathbf{f})\sim p_\theta(\cdot\mid\mathbf{I},\mathbf{c}),
  \quad \sum_{z=1}^{Z}c_z=N.
  \label{eq:csp}
\end{equation}
With element-set conditioning, the inputs are $\mathbf{I}$, $\mathcal{E}_{\mathrm{present}}=\{z:c_z>0\}$, and $N$. %The counts $\mathbf{c}$ are latent \mbox{(see Appendix~\ref{app:pxrd-conditions})}.

\subsection{Continuous Generative Flow}
\label{sec:prelim-flow}

For a Euclidean state $\mathbf{x}_0$, the distributions of $\widetilde{\mathbf{x}}_\sigma=\mathbf{x}_0+\sigma\boldsymbol{\varepsilon}$ with $\sigma>0$ and standard Gaussian noise $\boldsymbol{\varepsilon}$ define a continuous probability path~\cite{lipman2023flow,albergo2025stochastic}. We sample by integrating the probability flow ODE~\cite{karras2022elucidating}
\begin{equation}
  \frac{\mathrm{d}\mathbf{x}_\sigma}{\mathrm{d}\sigma}
  =\frac{\mathbf{x}_\sigma-D_\theta(\mathbf{x}_\sigma;\sigma)}{\sigma}
  \label{eq:flow-ode}
\end{equation}
from $\sigma_{\max}$ to $\sigma_{\min}$. With EDM preconditioning~\cite{karras2022elucidating}, the denoiser $D_\theta$ estimates the clean state as
\begin{equation}
  D_\theta(\mathbf{x}_\sigma;\sigma)
  =c_{\mathrm{skip}}\mathbf{x}_\sigma
  +c_{\mathrm{out}}F_\theta(c_{\mathrm{in}}\mathbf{x}_\sigma;c_{\mathrm{noise}}).
  \label{eq:precond-flow}
\end{equation}
For the crystal state $(\mathbf{y},\mathbf{f},\mathbf{e})$, the TDiT backbone $F_\theta$ jointly processes all channels at noise levels $\boldsymbol{\sigma}=(\sigma_y,\sigma_f,\sigma_e)$ \mbox{(see Appendix~\ref{app:flow-details})}.

\section{Model Architecture}
\label{sec:method}

DiffraCSP couples global cell and local site representations via the dual-stream denoiser TDiT in \S\ref{sec:method-twinnite}. We jointly denoise element, lattice, and coordinate channels under the physics-informed asynchronous schedule in \S\ref{sec:method-schedule}, while noise-dependent gates regulate the contribution of element-adaptive periodic Gaussian overlaps in \S\ref{sec:method-geometry}.

\subsection{TDiT Denoising Architecture}
\label{sec:method-twinnite}

\begin{figure*}[!t]
    \centering
    \includegraphics[width=\textwidth]{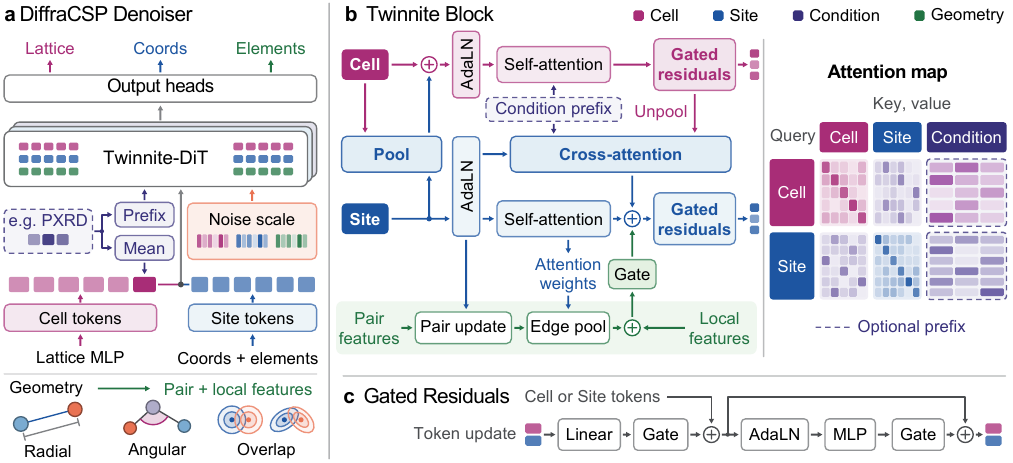}
    \caption{\textbf{TDiT.} \textbf{a.} The denoiser represents the cell and atomic sites in separate streams. For PXRD-CSP, the mean of the projected PXRD tokens conditions the lattice token, and individual patches supply attention keys and values. \textbf{b.} Cell tokens pool site features. Sites query the updated cell tokens and reuse their self-attention weights to aggregate pair features. \textbf{c.} Both streams use gated residual connections around the attention and feedforward sublayers.}
    \label{fig:twinnite}
\end{figure*}

\paragraph{Cell and site representations.}
We parameterize $F_\theta$ with TDiT, a dual-stream diffusion Transformer~\cite{peebles2023scalable,esser2024scaling}. As shown in Figure~\ref{fig:twinnite}a, the cell stream comprises a lattice token and $K$ learned registers~\cite{darcet2024vision}. A multilayer perceptron (MLP) maps the preconditioned lattice encoding to the lattice token. At each site, separate MLPs project the preconditioned element embedding and Fourier features of the fractional coordinates~\cite{tancik2020fourier}. We sum their outputs to initialize the site token. Linear heads predict residuals for the lattice encoding and fractional coordinates from the lattice and site tokens, respectively. In DNG, an additional site head predicts a residual in the element embedding space.

\paragraph{PXRD conditioning.}
We divide the full normalized PXRD profile $\mathbf I$ into overlapping patches~\cite{gao2026xdecomposer,nie2023time}. A one-dimensional convolution embeds each patch, and a Transformer models dependencies across diffraction angles. We add the mean of the projected PXRD tokens to the lattice token. Cell tokens attend to individual PXRD tokens in every block, and site tokens attend to them in blocks 4, 8, and 12. Under element-set conditioning, we use an element count predictor based on a masked diffusion model (MDM)~\cite{sahoo2024simple}. Before structural denoising, the predictor infers the count vector
$\mathbf c$ from $\mathbf I$, $\mathcal E_{\mathrm{present}}$, and $N$, as detailed in Algorithm~\ref{alg:composition}.

\paragraph{Communication between streams.}
As shown in Figure~\ref{fig:twinnite}b, cell tokens pool site features before site tokens attend to the updated cell tokens. We initialize each pair representation by adding projections of the two element embeddings to pairwise geometric features. In each block, site tokens $i$ and $j$ jointly update their pair representation via a residual connection~\cite{jumper2021highly}. Each head $a$ projects the normalized pair features $\hat{\mathbf p}_{ij}$ to a scalar bias
$H^{(a)}_{ij}=g_a\,\mathbf w_a^\top\hat{\mathbf p}_{ij}$, where $g_a$ is a noise-dependent gate.

For attention pooling~\cite{lee2019set}, we project cell tokens to queries $\mathbf Q_c$ and site tokens to keys $\mathbf K_s$, both of dimension $d_p$. The pooling weights and the induced bias between registers are
\begin{equation}
    \mathbf R=\operatorname{softmax}_{j}\!\left(
    \frac{\mathbf Q_c\mathbf K_s^\top}{\sqrt{d_p}}\right),
    \quad
    \mathbf B_c^{(a)}=\mathbf R_0\mathbf H^{(a)}\mathbf R_0^\top .
    \label{eq:pool}
\end{equation}
Each row of $\mathbf R\in\mathbb R^{(K+1)\times N}$ pools site features for one cell token. A gated projection adds the pooled features to that token. The $K$ register rows $\mathbf R_0$ determine the bias $\mathbf B_c^{(a)}$ added to the attention logits between registers.

We normalize site self- and cross-attention to cell tokens separately. Each site head $a$ computes self-attention weights
\begin{equation}
    \alpha^{(a)}_{ij}
    =\operatorname{softmax}_{j}\!\left(
    \frac{(\mathbf q_i^{(a)})^\top\mathbf k_j^{(a)}}{\sqrt{d_s}}
    +H^{(a)}_{ij}\right),
    \label{eq:edge-pool}
\end{equation}
where $d_s$ is the per-head query dimension, and reuses them to pool pair features into a message $\mathbf m^{(a)}_i=\sum_j\alpha^{(a)}_{ij}\hat{\mathbf p}_{ij}$. We concatenate these messages across heads, project them to the site dimension, and add rescaled local geometric features. Scaled by the mean site-head gate, this update is added to both attention outputs. As shown in \mbox{Figure~\ref{fig:twinnite}c}, both streams use gated residuals around attention and feedforward sublayers. Zero-initialized noise-embedding projections control adaptive layer normalization (AdaLN) and residual gates~\cite{peebles2023scalable}.
% We normalize site self-attention and cross-attention to cell tokens separately. Each site head $a$ reuses its self-attention weights $\alpha^{(a)}_{ij}$ to aggregate pair features into a message $\mathbf m^{(a)}_i$,
% \begin{equation}
%     \begin{aligned}
%     \alpha^{(a)}_{ij}
%     &=\operatorname{softmax}_{j}\!\left(
%     \frac{(\mathbf q_i^{(a)})^\top\mathbf k_j^{(a)}}{\sqrt{d_s}}
%     +H^{(a)}_{ij}\right),\\
%     \mathbf m^{(a)}_i&=\sum_j\alpha^{(a)}_{ij}\hat{\mathbf p}_{ij}.
%     \end{aligned}
%     \label{eq:edge-pool}
% \end{equation}
% Here $d_s$ is the query dimension per head. We concatenate the messages across heads, project them to the site token dimension, and add the rescaled local geometric features. The mean gate across site heads scales this geometric update, which we add to the self-attention and cross-attention outputs. As shown in \mbox{Figure~\ref{fig:twinnite}c}, both streams use gated residual connections around the attention and feedforward sublayers. Zero-initialized projections of noise embeddings control adaptive layer normalization (AdaLN) and the residual gates~\cite{peebles2023scalable}.

\paragraph{Noise-dependent geometry gates.}
% Interatomic distances depend on the lattice metric and fractional coordinates. We condition each geometric gate on the mean of their log-noise inputs, $\bar c_{\mathrm{noise}}=(c_{\mathrm{noise},y}+c_{\mathrm{noise},f})/2$. A learned coefficient $\kappa_a>0$ and bias $b_a$ define the gate
% \begin{equation}
%     g_a=\operatorname{sigmoid}\!\left(b_a-\kappa_a\bar c_{\mathrm{noise}}\right).
%     \label{eq:noise-gate}
% \end{equation}
% As geometric noise decreases, $g_a$ increases monotonically and gives greater weight to geometry in both streams.

At high noise levels, perturbations to the lattice metric and fractional coordinates can distort interatomic distances and local coordination environments. We therefore condition each gate on their mean log-noise input $\bar c_{\mathrm{noise}}=(c_{\mathrm{noise},y}+c_{\mathrm{noise},f})/2$. In each block $\ell$, every attention head $a$ in either stream learns a gate shared across all site pairs,
\begin{equation}
    g_{\ell,a}=\operatorname{sigmoid}\!\left(
    b_{\ell,a}-\operatorname{softplus}(\tilde\kappa_{\ell,a})
    \,\bar c_{\mathrm{noise}}\right).
    \label{eq:noise-gate}
\end{equation}
The softplus parameterization ensures that each gate increases monotonically as geometric noise decreases. The learned parameters allow individual heads to determine when and how rapidly to increase the contribution of geometry during denoising.

\subsection{Asynchronous Noise Schedule}
\label{sec:method-schedule}

% \begin{wrapfigure}[12]{l}{0.37\columnwidth}
%     \centering
%     \includegraphics[width=\linewidth]{figures/03-Asynchronous-noise-schedule.pdf}
%     \caption{Noise schedules for the element ($e$), lattice ($y$), and coordinate ($f$) channels.}
%     \label{fig:async-schedule}
% \end{wrapfigure}

In DNG, we jointly denoise element embeddings $\mathbf e$, the lattice encoding $\mathbf y$, and fractional coordinates $\mathbf f$~\cite{bao2023one,campbell2024generative}. We assign the lowest noise level to $\mathbf e$ so that element-specific bonding preferences can guide geometric refinement. Since the lattice metric sets the physical scale of fractional displacements, we keep the noise level of $\mathbf y$ below that of $\mathbf f$.
\begin{wrapfigure}[12]{l}{0.37\columnwidth}
    \centering
    \includegraphics[width=\linewidth]{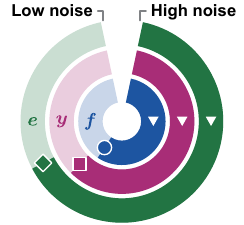}
    \caption{Noise schedules for the element ($e$), lattice ($y$), and coordinate ($f$) channels.}
    \label{fig:async-schedule}
\end{wrapfigure}
% As illustrated in \mbox{Figure~\ref{fig:async-schedule}}, the three channels follow distinct schedules over the same denoising interval. We use a M\"obius map~\cite{esser2024scaling} to transform the common time $u\in[0,1]$ into a channel-specific time $u_q$,
% \begin{equation}
%     u_q(u)=\frac{\gamma_q u}{1+(\gamma_q-1)u},
%     \quad
%     \sigma_q(u)=\Psi_\rho^{-1}\!\big(u_q(u)\big).
%     \label{eq:mobius-schedule}
% \end{equation}
% Here $\gamma_q>0$ controls the time transformation and $\Psi_\rho^{-1}$ is a decreasing power-law schedule~\cite{karras2022elucidating}. Choosing $\gamma_e>\gamma_y>\gamma_f$ yields $\sigma_e(u)<\sigma_y(u)<\sigma_f(u)$ for $0<u<1$ (see Appendix~\ref{app:proof-mobius}). In PXRD-CSP, we fix the element embeddings and set $\sigma_e(u)=0$. The channel noise levels trace a curve $\Gamma=\{\boldsymbol{\sigma}(u):u\in[0,1]\}$ per task.
As illustrated in \mbox{Figure~\ref{fig:async-schedule}}, the three channels in DNG share the same initial and final noise levels but reach intermediate levels at different times. We derive all three schedules from a common decreasing power-law schedule $\Psi_\rho^{-1}$~\cite{karras2022elucidating}. For each channel $q\in\{e,y,f\}$, we apply a M\"obius transformation~\cite{esser2024scaling} with parameter $\gamma_q>0$ to the shared denoising time $u\in[0,1]$,
\begin{equation}
    \sigma_q(u)=\Psi_\rho^{-1}\!\left(
    \frac{\gamma_q u}{(1-u)+\gamma_q u}
    \right).
    \label{eq:mobius-schedule}
\end{equation}
Setting $\gamma_q=1$ recovers the base schedule, while larger values advance noise decay. Choosing $\gamma_e>\gamma_y>\gamma_f$ yields $\sigma_e(u)<\sigma_y(u)<\sigma_f(u)$ for $0<u<1$ (see Appendix~\ref{app:proof-mobius}). In PXRD-CSP, we fix the element embeddings and set $\sigma_e(u)=0$. The channel noise levels trace a task-specific curve $\Gamma=\{\boldsymbol{\sigma}(u):u\in[0,1]\}$.
\paragraph{Stochastic sampling.}
Stochastic churn temporarily raises the noise level before a denoising step~\cite{karras2022elucidating}. We multiply the base noise level $\bar\sigma(u)=\Psi_\rho^{-1}(u)$ by $1+\chi$ and cap the result at $\sigma_{\max}$. The resulting time $\hat u\leq u$ determines the perturbation scale for every active channel,
\begin{equation}
    \begin{aligned}
    \hat u&=\Psi_\rho\!\left(\min\{(1+\chi)\bar\sigma(u),\sigma_{\max}\}\right),\\
    \hat{\mathbf x}_q&=\mathbf x_q+s_{\mathrm{noise}}\,
    \sqrt{\sigma_q(\hat u)^2-\sigma_q(u)^2}\,\boldsymbol{\varepsilon}_q .
    \end{aligned}
    \label{eq:churn}
\end{equation}
The parameter $\chi\geq0$ controls the increase in noise level, and $s_{\mathrm{noise}}$ scales the independent standard Gaussian perturbations $\boldsymbol{\varepsilon}_q$. As shown in Algorithm~\ref{alg:sampling}, we evaluate the denoiser on $\Gamma$ at $\hat u$ for prediction and at the next scheduled time for correction. Both updates use the step scaling defined in Appendix~\ref{app:proof-churn}.

\subsection{Periodic Gaussian Overlapping}
\label{sec:method-geometry}

\begin{figure}[!htbp]
    \centering
    \includegraphics[width=\columnwidth]{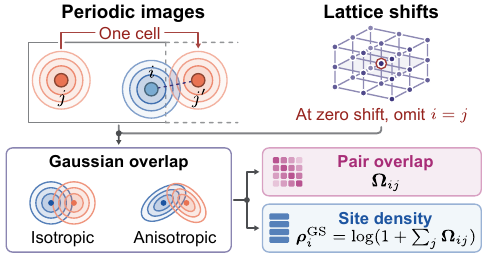}
    \caption{\textbf{Periodic Gaussian overlap.} Site $j$ and its periodic image $j'$ contribute to the pair feature $\boldsymbol{\Omega}_{ij}$. Summing over neighbors and applying $\log(1+\cdot)$ yields the site feature $\boldsymbol{\rho}_i^{\mathrm{GS}}$.}
    \label{fig:periodic-overlap}
\end{figure}

We compute radial and angular features~\cite{behler2007generalized,gasteiger2020directional} from the current fractional coordinates and lattice metric $\mathbf G$. Element-adaptive Gaussian kernels~\cite{bartok2013representing,kerbl20233d} encode local coordination across unit-cell boundaries. For each overlap channel $c$, we predict the kernel width $s_{i,c}$ from the preconditioned element embedding at site $i$ and $\bar c_{\mathrm{noise}}$.
As illustrated in Figure~\ref{fig:periodic-overlap}, summing the overlaps between the kernel at $i$ and those at periodic images of $j$ yields the pair feature $\boldsymbol{\Omega}_{ij}$. Aggregating these features over $j$ yields the site feature $\boldsymbol{\rho}_i^{\mathrm{GS}}$.

We wrap the fractional displacement between sites $i$ and $j$ componentwise and add an integer shift $\mathbf n$. The squared Cartesian distance for the resulting displacement $\mathbf d_{ij,\mathbf n}$ is $r_{ij,\mathbf n}^2=\mathbf d_{ij,\mathbf n}^\top\mathbf G\mathbf d_{ij,\mathbf n}$. With $\mathcal G_{ij}=\{\mathbf n\in\{-1,0,1\}^3:(j,\mathbf n)\ne(i,\mathbf 0)\}$, the pairwise overlap in channel $c$ is
\begin{equation}
    \Omega_{ij,c}
    =\left(\frac{2s_{i,c}s_{j,c}}{s_{i,c}^2+s_{j,c}^2}\right)^{3/2}
    \sum_{\mathbf n\in\mathcal G_{ij}}
    \exp\!\left(-\frac{r_{ij,\mathbf n}^2}{2v_{ij,\mathbf n,c}}\right).
    \label{eq:gs-overlap}
\end{equation}
The 12 isotropic overlap channels use $v_{ij,\mathbf n,c}=s_{i,c}^2+s_{j,c}^2$. The four directional channels adjust this variance using the displacement direction and local environments of both sites (Appendix~\ref{app:geo-details}). Separate MLPs combine the pair and site overlap features with the corresponding radial and angular features. The gates in \cref{eq:noise-gate} weight these geometric contributions to attention and site updates.

\subsection{Training and Inference}
\label{sec:method-training}

\paragraph{Training.}
We perturb the clean state of each crystal, $\mathbf x_0^{(b)}=(\mathbf y_b,\mathbf f_b-\tfrac12,\mathbf A_b\mathbf P)$, with Gaussian noise at levels
$\boldsymbol{\sigma}\in\Gamma$~\cite{lipman2023flow,albergo2025stochastic}. For each active channel $q\in\mathcal U$, we train $D_\theta$ with the noise-weighted loss~\cite{karras2022elucidating}
\begin{equation}
    \mathcal L_q =
    \frac{1}{M_q}\sum_b w_{b,q}
    \left\|W_q\!\left(D_{\theta,q}^{(b)}
    -\mathbf x_{0,q}^{(b)}\right)\right\|_F^2,
    \label{eq:channel-denoising}
\end{equation}
where $w_{b,q}=c_{\mathrm{out}}(\sigma_{b,q})^{-2}$ and $M_q$ normalizes the per-channel loss, as detailed in Appendix~\ref{app:training-details}. The operator $W_f$ wraps coordinate residuals periodically~\cite{jiao2023diffcsp,miller2024flowmm}, whereas $W_y=W_e=\mathrm{Id}$. With fixed channel weights $\lambda_q$, we minimize
\begin{equation}
    \mathcal L_{\mathrm{flow}} =
    \left\{\begin{array}{@{}l@{\enspace}l@{}}
        \mathbb E[\lambda_y\mathcal L_y+\lambda_f\mathcal L_f+
        \lambda_e\mathcal L_e], & \text{DNG},\\
        \mathbb E[\lambda_y\mathcal L_y+\lambda_f\mathcal L_f],
        & \text{PXRD-CSP}.
    \end{array}\right.
    \label{eq:train-loss}
\end{equation}
For PXRD-CSP, we first train $D_\theta$ jointly with its PXRD encoder using reference element labels. For element-set conditioning, we then freeze the encoder and
fine-tune $D_\theta$ together with the pretrained element-count predictor by minimizing $\mathcal L_{\mathrm{flow}}+\mathcal L_{\mathrm{comp}}$, where $\mathcal L_{\mathrm{comp}}$ denotes the negative log-likelihood of the reference counts, derived in Appendix~\ref{app:proof-dp}.

\paragraph{Inference.}
For PXRD-CSP, we use the given or predicted element counts and, for each element $z$, assign the fixed embedding $\mathbf P_z$ to $c_z$ sites. In both tasks, the active channels are initialized with independent Gaussian noise and jointly denoised along $\Gamma$. The final state is then extrapolated to zero noise, from which the crystal is decoded.

\section{Experiments}
\label{sec:exp}

We evaluate DiffraCSP on unconditional DNG and on PXRD-CSP under both in-distribution (IID) and out-of-distribution (OOD) regimes, along with systematic ablations and analyses of sampling efficiency and robustness.

\subsection{Experimental Settings}
\label{sec:exp_setup}

\paragraph{Benchmark.}
We evaluate DiffraCSP for PXRD-CSP on both MP-20~\citep{xie2022cdvae} and PXRD-Bench~\citep{woo2026pxrdbench}. MP-20 comprises inorganic crystals spanning 89 elements with up to 20 atoms per primitive cell and also serves as our benchmark for unconditional DNG. PXRD-Bench extends the evaluation to crystals with up to 52 atoms per primitive cell and provides one IID and three OOD splits (Appendix~\ref{app:datasets}). The three OOD splits assess zero-shot generalization to unseen composition--prototype pairs (\emph{Pair OOD}), structural prototypes (\emph{Prototype OOD}), and reduced chemical formulas (\emph{Composition OOD}), respectively.

\paragraph{Baselines.}
We compare DiffraCSP against strong DNG baselines, including the equivariant graph models DiffCSP~\citep{jiao2023diffcsp}, FlowMM~\citep{miller2024flowmm}, and MatterGen~\citep{zeni2025mattergen}, and the Transformer-based generators CrystalDiT~\citep{yi2025crystaldit}, ADiT~\citep{joshi2025adit}, and Crystalite~\citep{veljkovic2026crystalite}. For PXRD-CSP, we compare against XRDiff~\citep{segal2026xrdiff} and Bragglite~\citep{woo2026pxrdbench} under both composition settings, with Crystalyze~\citep{riesel2024crystalyze}, PXRDGen~\citep{li2025pxrdgen}, and RealPXRD-Solver~\citep{li2026realpxrd} additionally included under \emph{Exact Counts}. To assess the contribution of diffraction data, we include DiffCSP on MP-20 and Crystalite on both benchmarks as composition-only baselines. All methods follow the same evaluation protocol within each task. Implementation details for DiffraCSP and the baselines are provided in Appendices~\ref{app:hyperparams} and~\ref{app:baselines}, respectively.

\paragraph{Evaluation Metrics.}
We adopt the standard evaluation metrics for DNG~\citep{veljkovic2026crystalite} and PXRD-CSP~\citep{woo2026pxrdbench}. For DNG, we report structural and compositional validity, uniqueness, novelty, stability, and the joint U.N.\ and S.U.N.\ rates (\%). To assess stability, we jointly relax the lattice and atomic positions using \mbox{NequIP-OAM-L}. Wasserstein-1 distances for density and arity quantify distributional fidelity, while sampling time (s per 1,000 crystals) measures generation efficiency. For PXRD-CSP, Top-1 and Top-20 match rates (\%) measure structure recovery on the first attempt and within 20 candidates, respectively. We use pymatgen's StructureMatcher~\citep{ong2013pymatgen} with lattice, site, and angle tolerances of $(0.3,0.5,10^\circ)$ for DNG and $(0.2,0.3,5^\circ)$ for PXRD-CSP. See Appendix~\ref{app:baselines} for metric definitions.

\begin{table*}[!tb]
\centering
\caption{\textbf{Out-of-distribution generalization on PXRD-Bench}. Top-$k$ match rates (\%) on splits holding out polymorph pairs, structural prototypes, and compositions. Best and second-best results within each setting are in \textbf{bold} and \underline{underlined}.}
\label{tab:pxrd_ood}
\small
\renewcommand{\arraystretch}{0.95}  %
\setlength{\tabcolsep}{4.5pt}
\begin{tabular*}{0.85\textwidth}{@{\extracolsep{\fill}}lcccccc@{}}
\toprule
& \multicolumn{2}{c}{Pair OOD} & \multicolumn{2}{c}{Prototype OOD} & \multicolumn{2}{c}{Composition OOD} \\
\cmidrule(lr){2-3} \cmidrule(lr){4-5} \cmidrule(lr){6-7}
\textbf{Model} & Top-1 $\uparrow$ & Top-20 $\uparrow$ & Top-1 $\uparrow$ & Top-20 $\uparrow$ & Top-1 $\uparrow$ & Top-20 $\uparrow$ \\
\midrule
\multicolumn{7}{l}{\emph{Exact Counts (Known Stoichiometry)}} \\
PXRDGen                   & 62.40 & 89.98 & 7.55  & 33.97 & 63.80 & 89.61 \\
RealPXRD-Solver           & 58.94 & 88.88 & 3.31  & 17.52 & 62.90 & 90.66 \\
XRDiff                    & 47.48 & 83.87 & 2.36  & 18.51 & 50.13 & 84.16 \\
Crystalyze                & 16.06 & 39.53 & 0.58  & 3.19  & 14.00 & 36.91 \\
Crystalite (comp.\ only)  & 16.81 & 69.75 & 1.39  & 11.12 & 27.30 & 73.32 \\
Bragglite                 & \underline{75.26} & \underline{94.18} & \underline{12.37} & \underline{35.89} & \underline{77.27} & \underline{94.55} \\
\textbf{DiffraCSP}        & \textbf{83.52} & \textbf{96.15} & \textbf{20.47} & \textbf{51.46} & \textbf{82.96} & \textbf{95.52} \\
\midrule
\multicolumn{7}{l}{\emph{Elements + $N$ (Unknown Stoichiometry)}} \\
XRDiff                    & 21.89 & 49.57 & 0.59  & 4.49  & 24.02 & 51.39 \\
Bragglite                 & \underline{54.46} & \underline{80.01} & \underline{4.08} & \underline{13.86} & \underline{57.27} & \underline{82.13} \\
\textbf{DiffraCSP}        & \textbf{80.72} & \textbf{94.61} & \textbf{16.26} & \textbf{42.21} & \textbf{79.63} & \textbf{93.87} \\
\bottomrule
\end{tabular*}
\end{table*}

\subsection{De Novo Crystal Generation}
\label{sec:exp_dng}

% Table~\ref{tab:dng_mp20} reports unconditional \emph{de novo} generation results. Crystalla achieves the fastest sampling at \mbox{6.4\,s/1k} and ranks second in S.U.N.\ at 42.68\%, outperforming all diffusion and flow-matching baselines except Crystalite. We attribute this balance to coupling our asynchronous schedule with noise-gated geometric modeling. At fixed composition and cell volume, atomic displacements alter stability without affecting mass density. Exploiting this distinction, the schedule maintains lower noise for element and lattice channels than for fractional coordinates during joint denoising, allowing Crystalla to explore diverse atomic arrangements. As geometric noise decays, noise-dependent gates in Twinnite-DiT progressively upweight element-adaptive periodic Gaussian overlaps to refine local coordination. In 25 sampling steps, Crystalla closely matches the reference mass density distribution with higher uniqueness and novelty than Crystalite. Appendix~\ref{app:dng_cases} shows generated crystal examples.

\begin{figure}[!htbp]
\centering
\includegraphics[width=\columnwidth]{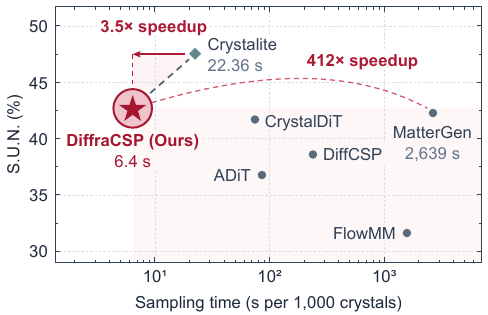}
\caption{\textbf{S.U.N.\ versus sampling time for unconditional \emph{de novo} generation on MP-20.} The lower-right shaded region marks baselines with both lower S.U.N.\ and slower sampling than DiffraCSP.}
\label{fig:dng_mp20}
\end{figure}

As shown in Figure~\ref{fig:dng_mp20}, DiffraCSP lies on the Pareto frontier of generation quality and sampling efficiency for unconditional \emph{de novo} generation on MP-20, achieving the second-highest S.U.N.\ rate (42.68\%) and the fastest sampling speed (\mbox{6.4\,s/1k} in 25 steps) across all models, each evaluated on 10,000 samples. Compared with all diffusion and flow-matching baselines except Crystalite, DiffraCSP attains both higher S.U.N.\ and faster sampling, placing them in the lower-right shaded region. Specifically, DiffraCSP delivers a $412\times$ speedup over MatterGen while running $3.5\times$ faster than Crystalite. We attribute this balance to coupling our asynchronous schedule with noise-gated geometric modeling. At fixed composition and cell volume, atomic displacements alter stability without affecting mass density. Exploiting this distinction, the schedule maintains lower noise for element and lattice channels than for fractional coordinates during joint denoising, allowing DiffraCSP to explore diverse atomic arrangements. As geometric noise decays, noise gates in TDiT progressively upweight element-adaptive periodic Gaussian overlaps to refine local coordination. Table~\ref{app:dng_table} in Appendix~\ref{app:baselines-dng} reports full metrics, showing that DiffraCSP closely matches the reference mass density distribution with higher uniqueness and novelty than Crystalite. Appendix~\ref{app:dng_cases} shows generated crystals.

\begin{table}[!tb]
\centering
\caption{\textbf{In-distribution PXRD-CSP.} Top-$k$ match rates (\%) on simulated PXRD. Best per setting in \textbf{bold}, second best \underline{underlined}.}
\label{tab:pxrd_iid}
\small
\renewcommand{\arraystretch}{0.95}  %
\setlength{\tabcolsep}{1.25pt}
\begin{tabular*}{0.95\columnwidth}{@{\extracolsep{\fill}}lcccc@{}}
\toprule
& \multicolumn{2}{c}{MP-20} & \multicolumn{2}{c}{PXRD-Bench IID} \\
\cmidrule(lr){2-3} \cmidrule(lr){4-5}
Model & Top-1 $\uparrow$ & Top-20 $\uparrow$ & Top-1 $\uparrow$ & Top-20 $\uparrow$ \\
\midrule
\multicolumn{5}{l}{\emph{Exact Counts (Known Stoichiometry)}} \\
PXRDGen                   & 54.75 & 77.99 & 62.50 & 88.90 \\
RealPXRD-Solver           & 56.35 & 80.61 & 60.45 & 89.50 \\
XRDiff                    & 55.10 & 78.11 & 48.58 & 83.42 \\
Crystalyze                & 29.32 & 48.03 & 13.92 & 36.26 \\
DiffCSP (comp.\ only)     & 52.17 & 77.28 & ---   & ---   \\
Crystalite (comp.\ only)  & 61.42 & 78.64 & 30.54 & 75.49 \\
Bragglite                 & \underline{70.85} & \underline{82.59} & \underline{76.48} & \underline{93.81} \\
\textbf{DiffraCSP}        & \textbf{72.29} & \textbf{87.06} & \textbf{82.05} & \textbf{95.21} \\
\midrule
\multicolumn{5}{l}{\emph{Elements + $N$ (Unknown Stoichiometry)}} \\
XRDiff                    & 34.29 & 46.13 & 22.45 & 49.78 \\
Bragglite                 & \underline{47.48} & \textbf{71.51} & \underline{56.53} & \underline{81.59} \\
\textbf{DiffraCSP}        & \textbf{58.25} & \underline{71.05} & \textbf{79.17} & \textbf{93.43} \\
\bottomrule
\end{tabular*}
\par{\raggedright\footnotesize\noindent \emph{Note:} Following PXRD-Bench~\citep{woo2026pxrdbench}, we use DiffCSP~\citep{jiao2023diffcsp} as a composition-only baseline on MP-20 and Crystalite on both benchmarks.\par}

% Note: Following PXRD-Bench~\citep{woo2026pxrdbench}, we use DiffCSP~\citep{jiao2023diffcsp} as a composition-only baseline on MP-20 and Crystalite on both benchmarks.
\end{table}

\subsection{PXRD-Conditioned Crystal Generation.}
\label{sec:exp_pxrd}

\paragraph{In-distribution structure solution.}
Table~\ref{tab:pxrd_iid} reports in-distribution results. Under \emph{Exact Counts}, DiffraCSP achieves the highest Top-1 and Top-20 match rates on both benchmarks, improving Top-1 over Bragglite by 5.57\% on PXRD-Bench IID. These gains stem from coupling full-profile encoding with dual-stream conditioning. Same-composition structures can yield similar peaks over a narrow angular range. By encoding the full profile as overlapping patches, DiffraCSP relates local peak shapes to reflections at other angles. In each block, the cell stream fuses diffraction and pooled site features to refine the lattice metric. The site stream then conditions on the updated cell state to refine fractional coordinates, attending directly to diffraction patches in selected blocks. Under \emph{Elements + $N$}, DiffraCSP retains its Top-1 lead on both benchmarks, even outperforming all exact-count baselines on PXRD-Bench IID. Full results appear in Appendix~\ref{app:pxrd_iid}.

\paragraph{Out-of-distribution structure solution.}
In Table~\ref{tab:pxrd_ood}, DiffraCSP achieves the highest Top-1 and Top-20 match rates across all three OOD splits under both settings. Top-20 gains over Bragglite peak on Prototype OOD at 15.57\% under \emph{Exact Counts} and 28.35\% under \emph{Elements + $N$}. On Pair and Composition OOD, target prototypes appear in training with other formulas. Prototype OOD is more challenging because each test formula appears in training only with other prototypes, making familiar polymorphs plausible alternatives. These gains partly reflect how DiffraCSP combines local coordination with diffraction constraints. Distinct polymorphs can share local coordination motifs despite differing long-range order. DiffraCSP captures these motifs across cell boundaries via element-adaptive periodic Gaussian overlaps. Peak positions constrain the lattice metric, while relative intensities help distinguish alternative motif arrangements within the cell. Appendix~\ref{app:pxrd_ood} provides the full OOD breakdown.

\subsection{Ablation Studies}
\label{sec:ablation}
We analyze how the noise schedule and periodic geometry govern stability and novelty in DNG, and how diffraction constraints influence exploration and refinement.

\begin{table}[!htb]
\centering
\caption{\textbf{Geometry and schedule ablations (\%).} Reported metrics are structural validity, compositional validity, stability, and S.U.N. Best results are in \textbf{bold}.}
\label{tab:ablation_arch}
\footnotesize
\renewcommand{\arraystretch}{1}
\setlength{\tabcolsep}{1.2pt}
\begin{tabular*}{0.95\columnwidth}{@{\extracolsep{\fill}}lcccc@{}}
\toprule
Model variant & Struct.$\uparrow$ & Comp.$\uparrow$ & Stable$\uparrow$ & S.U.N.$\uparrow$ \\
\midrule
Full DiffraCSP & 99.55 & \textbf{81.49} & \textbf{56.55} & \textbf{42.68} \\
\quad -w/o Gaussian Overlap & 99.60 & 79.01 & 48.63 & 39.47 \\
\quad -w/o Noise Gating & 99.36 & 80.02 & 46.63 & 37.87 \\
\quad Equal Noise Levels & 99.55 & 80.42 & 47.05 & 38.43 \\
\quad Reversed Order & \textbf{99.81} & 80.17 & 46.39 & 38.39 \\
\bottomrule
\end{tabular*}
\end{table}

\paragraph{Noise schedule.}
Table~\ref{tab:ablation_arch} shows that equalizing channel noise or reversing its order reduces S.U.N.\ by over 4 percentage points. Although both schedules increase the fraction of unique and novel crystals, stability within this subset falls sharply, as detailed in Appendix~\ref{app:ablation_res}. Keeping element and lattice noise below coordinate noise during joint denoising allows element-specific bonding preferences and the evolving lattice metric to guide atomic placement.

\paragraph{Local geometry.}
Structural validity varies by under 0.5 percentage points across variants, whereas stability depends strongly on local geometric modeling. Removing periodic Gaussian overlaps lowers stability by nearly 8 percentage points, and removing noise gating by nearly 10. Element-adaptive overlaps encode local coordination across cell boundaries, while noise gating in TDiT increases their weight as interatomic distances become reliable.

\begin{table}[htbp]
\centering
\caption{\textbf{Exploration and geometric refinement ablations (\%).} Reported metrics are S.U.N.\ for DNG and Top-$k$ match rates for PXRD-CSP under \emph{Exact Counts}. Best results are in \textbf{bold}.}
\label{tab:inference_ablation}
\label{tab:ablation_dng_sampler}
\label{tab:ablation_pxrd_sampler}
\footnotesize
\setlength{\tabcolsep}{1.5pt}
\renewcommand{\arraystretch}{1}
\begin{tabular*}{\columnwidth}{@{\extracolsep{\fill}}lccc@{}}
\toprule
& DNG & \multicolumn{2}{c}{PXRD-CSP} \\
\cmidrule(lr){2-2}\cmidrule(l){3-4}
Model variant & S.U.N.$\uparrow$ & Top-1$\uparrow$ & Top-20$\uparrow$ \\
\midrule
Full DiffraCSP & \textbf{42.68} & \textbf{72.29} & \textbf{87.06} \\
\quad -w/o Stochastic Churn & 34.66 & 57.33 & 77.47 \\
\quad -w/o Late Lattice Updates & 42.33 & 71.37 & 85.86 \\
\quad  Synchronous Denoising & 37.42 & 71.73 & 86.97 \\
\quad Time-Averaged Gates & 38.54 & 68.05 & 86.07 \\
\bottomrule
\end{tabular*}
\end{table}

\paragraph{Exploration and geometric refinement.}
In Table~\ref{tab:inference_ablation}, removing stochastic churn causes the largest drop in both tasks. Perturbing intermediate structures helps DiffraCSP explore alternative element combinations and coordination motifs in DNG, and distinct arrangements matching similar patterns in PXRD-CSP. Synchronous denoising affects DNG more than PXRD-CSP, as DNG places atoms using evolving element and lattice estimates, whereas PXRD-CSP fixes element types and constrains the lattice via peak positions. Time-averaged gates overweight geometry under noisy distances and underweight it once coordination stabilizes, lowering S.U.N.\ and Top-1 with less impact on Top-20. Freezing the clean lattice estimate late in denoising while the noisy lattice evolves leaves S.U.N.\ nearly unchanged yet degrades structure recovery, as small lattice shifts alter diffraction peaks while preserving local coordination. Further details appear in Appendix~\ref{app:inference-ablations}.

\subsection{Sensitivity Analysis}
\label{sec:sensitivity}

\begin{figure}[!tb]
\centering
\includegraphics[width=0.95\columnwidth]{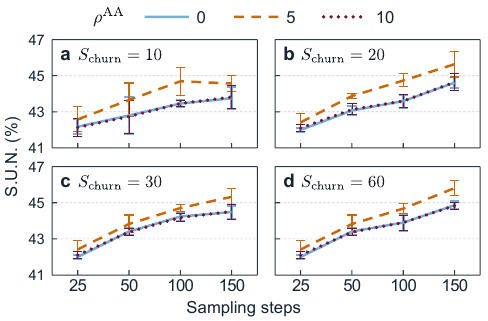}
\caption{\textbf{Sampling sensitivity.} Curves show mean S.U.N.\ across three seeds, with error bars denoting one sample standard deviation. Setting $\rho_{\mathrm{AA}}=0$ disables anti-annealing.}
\label{fig:sensitivity}
\end{figure}

\paragraph{Sampling steps and churn.}
As show in Figure~\ref{fig:sensitivity}, S.U.N.\ varies little with churn at 25 steps because three of the four churn levels reach the same per-step noise cap. At 150 steps, all four levels stay below this cap, and the strongest churn achieves the highest mean S.U.N.\ under every anti-annealing value. Although increasing from 25 to 150 steps further raises S.U.N., sampling cost grows sixfold, so we use 25 steps in the main experiments to balance S.U.N.\ and sampling speed.

\paragraph{Anti-annealing.}
At $\rho_{\mathrm{AA}}=10$, anti-annealing amplifies early geometric updates, whereas at $\rho_{\mathrm{AA}}=5$ amplification peaks later, when TDiT assigns greater weight to local coordination, as analyzed in Appendix~\ref{app:sampling-sensitivity}. Across all 13 distinct combinations of step count and effective churn in Figure~\ref{fig:sensitivity}, $\rho_{\mathrm{AA}}=5$ achieves the highest mean S.U.N., outperforming $\rho_{\mathrm{AA}}=10$ by $0.77\pm0.16$ percentage points on average. Compared with $\rho_{\mathrm{AA}}=5$, however, $\rho_{\mathrm{AA}}=10$ yields smaller $W_1$ distances to MP-20 for both mass density and arity, so we use $\rho_{\mathrm{AA}}=10$ in the main experiments, as shown in Appendix~\ref{app:aa-comparison}.

\section{Conclusion}
\label{sec:conclusion}

We presented DiffraCSP, a unified framework for \emph{de novo} crystal generation and structure discovery from powder diffraction, built on a shared TDiT backbone. During joint denoising, an asynchronous noise schedule allows elemental identities and the lattice metric to stabilize before atomic positions, increasing the yield of stable, unique, and novel crystals. By conditioning both streams on the whole PXRD, DiffraCSP further enables structure recovery even when compositional information is limited.
\textbf{Limitations and Future Work.} Despite these advances, two challenges remain. First, DiffraCSP struggles to distinguish polymorphs that share similar local coordination environments but differ in long-range periodic order. Second, generation quality degrades as the number of atoms per primitive cell increases. Explicitly modeling how local coordination motifs connect and repeat across the crystal could improve both generalization to unseen structural prototypes and generation quality in larger crystal systems

% Acknowledgements should only appear in the accepted version.
%\section*{Acknowledgements}

\section*{AI Use Statement}

Large language models were used to assist with code implementation,
schematic diagram preparation, and language polishing during this work. All
research hypotheses, methodological designs, mathematical proofs, experimental
configurations, and empirical analyses were conceived, reviewed, and verified
by the authors, who take full responsibility for the accuracy and integrity of
the entire paper.

\section*{Impact Statement}

This work introduces a generative framework for \textit{de novo} inorganic
crystal generation and crystal structure discovery from powder X-ray
diffraction. By accelerating both computational materials exploration and
experimental phase characterization, our approach has the potential to benefit
clean energy, catalysis, and functional materials research. Because candidate
structures are evaluated with simulated diffraction profiles and machine-learned
interatomic potentials, downstream applications still require first-principles
verification and standard laboratory safety protocols prior to physical
synthesis. We foresee no specific
adverse societal impacts requiring special mitigation beyond established
practices in computational materials science.

% \nocite{langley00}

\bibliography{example_paper}
\bibliographystyle{icml2027}

\newpage
\appendix
\onecolumn

\section{Methodological Details and Proofs}
\label{app:details-proofs}
\label{app:method}

\subsection{Crystal Representation and Continuous Flow}
\label{app:prelim}

\subsubsection{Crystal Encoding and Decoding}
\label{app:crystal-state}

\paragraph{Lattice metric.} Let $\mathbf{S}=\log(N^{-2/3}\mathbf{G})$ and $V=|\det\mathbf{L}|$. The identity $\det\mathbf{G}=V^2$ relates the trace of $\mathbf{S}$ to the volume per atom,
\begin{equation}
  \operatorname{tr}\mathbf{S}
  =\log\det(N^{-2/3}\mathbf{G})
  =\log(V^2/N^2)=2\log(V/N).
  \label{eq:prelim-volume}
\end{equation}

We vectorize the symmetric matrix $\mathbf{S}$ as
\begin{equation}
  \operatorname{svec}(\mathbf{S}) =
  (S_{11},S_{22},S_{33},\sqrt{2}S_{12},\sqrt{2}S_{13},\sqrt{2}S_{23})^\top.
  \label{eq:prelim-svec}
\end{equation}
The $\sqrt{2}$ factors give $\|\operatorname{svec}(\mathbf{S})\|_2=\|\mathbf{S}\|_F$. Let $\boldsymbol{\mu}$ and $\mathbf{s}$ denote the componentwise means and standard deviations of these vectors in the training set. With $d=0.3$, the affine map in \cref{eq:crystal-state} and the metric decoder are
\begin{equation}
  [\mathcal{T}(\mathbf{v})]_k=d\,\frac{v_k-\mu_k}{s_k},
  \qquad
  \mathbf{G}=N^{2/3}\exp\!\left(\operatorname{svec}^{-1}
  \!\left(\boldsymbol{\mu}+\mathbf{s}\odot(\mathbf{y}/d)\right)\right).
  \label{eq:prelim-metric-decode}
\end{equation}
The decoded metric has eigenvalues $N^{2/3}\exp(\lambda_i(\mathbf{S}))>0$. We clip $\mathbf{y}/d$ to $[-5,5]$ for geometry calculations.

\paragraph{Element embeddings.} We standardize features for period, group, block, and subshell occupancies~\cite{veljkovic2026crystalite} and scale each feature group by the inverse square root of its dimension. We project each element's feature vector onto the first $d_e=12$ principal components and normalize the resulting vector $\mathbf{P}_z$ to unit length. Nearest-neighbor decoding then reduces to
\begin{equation}
  \widehat{z}_i=\underset{1\leq z\leq Z}{\arg\max}\,
  \langle \widehat{\mathbf{e}}_i,\mathbf{P}_z\rangle .
  \label{eq:prelim-decode-species}
\end{equation}

\subsubsection{Element-Set Conditioning in PXRD-CSP}
\label{app:pxrd-conditions}

For $\mathcal{E}=\mathcal{E}_{\mathrm{present}}$, let $\mathcal{K}(\mathcal{E},N)$ denote the set of nonnegative integer vectors with support $\mathcal{E}$ and sum $N$. Under element-set conditioning~\cite{woo2026pxrdbench}, marginalizing the latent counts $\mathbf{c}=\mathbf{A}^{\top}\mathbf{1}_N$ gives
\begin{equation}
  p(\mathbf{y},\mathbf{f}\mid\mathbf{I},\mathcal{E},N)
  =\sum_{\mathbf{c}\in\mathcal{K}(\mathcal{E},N)}
  p(\mathbf{y},\mathbf{f}\mid\mathbf{I},\mathbf{c})\,
  p(\mathbf{c}\mid\mathbf{I},\mathcal{E},N).
  \label{eq:prelim-count-marginal}
\end{equation}

\subsubsection{Preconditioning and Channel-Specific Transport}
\label{app:flow-details}
\label{app:prelim-transport}

\paragraph{Probability flow.} Let $p_\sigma$ denote the density of $\widetilde{\mathbf{x}}_\sigma$ and $D^*(\mathbf{x};\sigma)=\mathbb{E}[\mathbf{x}_0\mid\widetilde{\mathbf{x}}_\sigma=\mathbf{x}]$. Differentiating the Gaussian convolution yields the score. Rewriting $\partial_\sigma p_\sigma=\sigma\Delta p_\sigma$ as a continuity equation gives the probability flow~\cite{karras2022elucidating},
\begin{equation}
  \nabla_{\mathbf{x}}\log p_\sigma(\mathbf{x})
  =\frac{D^*(\mathbf{x};\sigma)-\mathbf{x}}{\sigma^2},
  \qquad
  \frac{\mathrm{d}\mathbf{x}_\sigma}{\mathrm{d}\sigma}
  =-\sigma\nabla_{\mathbf{x}}\log p_\sigma(\mathbf{x}_\sigma).
  \label{eq:prelim-score}
\end{equation}
Replacing $D^*$ with $D_\theta$ yields \cref{eq:flow-ode}. The preconditioning coefficients in \cref{eq:precond-flow} are
\begin{equation}
  c_{\mathrm{skip}}=\frac{d^2}{d^2+\sigma^2},\quad
  c_{\mathrm{out}}=\frac{d\sigma}{\sqrt{d^2+\sigma^2}},\quad
  c_{\mathrm{in}}=\frac{1}{\sqrt{d^2+\sigma^2}},\quad
  c_{\mathrm{noise}}=\tfrac14\log\!\bigl(\max\{\sigma,10^{-12}\}\bigr).
  \label{eq:prelim-coefficients}
\end{equation}

\paragraph{Denoiser inputs.} For the element channel, $\mathbf{x}_e$ contains the current noisy embeddings in DNG and the fixed codebook vectors in PXRD-CSP. With $\mathbf{x}_{0,f}=\mathbf{f}-\tfrac12$, the network receives $(\mathbf{x}_f+\tfrac12)\bmod 1$ for coordinates and $c_{\mathrm{in}}\mathbf{x}_q$ for $q\in\{y,e\}$. The coordinate skip connection uses $\mathbf{x}_f$. We wrap coordinate residuals componentwise with $W_f(a)=a-\lfloor a+\tfrac12\rfloor$ and set $W_y=W_e=\mathrm{Id}$.

\paragraph{Channel-specific schedules.} Given observations $h$ and a noise schedule $\boldsymbol{\sigma}(u)$, we apply the chain rule to \cref{eq:flow-ode} and wrap the coordinate residual to obtain the deterministic velocity of channel $q$,
\begin{equation}
  \frac{\mathrm{d}\mathbf{x}_q}{\mathrm{d}u}
  =\frac{\sigma_q'(u)}{\sigma_q(u)}
  W_q\!\left(\mathbf{x}_q(u)
  -D_{\theta,q}(\mathbf{x}(u);\boldsymbol{\sigma}(u),h)\right),
  \qquad \sigma_q(u)>0 .
  \label{eq:prelim-channel-flow}
\end{equation}
We wrap coordinates after each update. In PXRD-CSP, the flow updates $\mathbf y$ and $\mathbf f$ with $\sigma_e=0$.

\subsection{Sampling and Ordering of Noise Levels}
\label{app:proof-mobius}

\paragraph{Sampling the training noise.}
We use the power-law schedule~\cite{karras2022elucidating}
\begin{equation}
    \Psi_\rho^{-1}(u)
    =\left[(1-u)\sigma_{\max}^{1/\rho}+u\sigma_{\min}^{1/\rho}\right]^\rho,
    \qquad 0<\sigma_{\min}<\sigma_{\max},\quad \rho>0 .
    \label{eq:base-noise}
\end{equation}
We use stratified sampling to draw one base noise level per crystal from a lognormal distribution. For a minibatch of $B_{\mathrm{train}}$ crystals, we partition $[0,1]$ into $B_{\mathrm{train}}$ equal intervals, draw one value uniformly from each interval, and randomly assign the values to crystals. For a crystal assigned $p$, let $z=\Phi^{-1}(p)$, where $\Phi$ is the standard normal cumulative distribution function. We clip the base noise level to obtain $\bar\sigma=\operatorname{clip}(\exp(-1.2+1.2z),\sigma_{\min},\sigma_{\max})$. Substituting $u=\Psi_\rho(\bar\sigma)$ into \cref{eq:mobius-schedule} gives the channel noise levels on $\Gamma$. The preconditioning scale in \cref{eq:prelim-coefficients} is $d=\sigma_{\mathrm{data}}=0.30$.

\paragraph{Relative noise levels during joint denoising.}
The M\"obius map in \cref{eq:mobius-schedule} preserves the endpoints $u_q(0)=0$ and $u_q(1)=1$. For $0<u<1$ and $\gamma_q>0$,
\begin{equation}
    \frac{\partial u_q}{\partial u}
    =\frac{\gamma_q}{[1+(\gamma_q-1)u]^2}>0,
    \qquad
    \frac{\partial u_q}{\partial\gamma_q}
    =\frac{u(1-u)}{[1+(\gamma_q-1)u]^2}>0 .
    \label{eq:mobius-derivatives}
\end{equation}
Since $\Psi_\rho^{-1}$ is strictly decreasing, all active channels denoise over the same interval, with larger $\gamma_q$ yielding lower noise at any fixed $u\in(0,1)$. For $\sigma^\star\in(\sigma_{\min},\sigma_{\max})$, let $v=\Psi_\rho(\sigma^\star)$. Solving $u_q(t_q^\star)=v$ gives the time $t_q^\star=v/[v+\gamma_q(1-v)]$ at which channel $q$ reaches $\sigma^\star$. Thus $t_e^\star<t_y^\star<t_f^\star$ in DNG and $t_y^\star<t_f^\star$ in PXRD-CSP.

\subsection{Noise Injection and Step Scaling}
\label{app:proof-churn}
\label{app:algorithms}% Legacy references point to the first sampling procedure.

\paragraph{Noise injection along the schedule.}
Since $\Psi_\rho$ decreases, the noise increase in \cref{eq:churn} gives $\hat u\leq u$ and $\hat\sigma_q=\sigma_q(\hat u)\geq\sigma_q(u)$. For a Gaussian perturbation $\mathbf x_q=\mathbf x_{0,q}+\sigma_q\boldsymbol{\epsilon}_q$ with $\sigma_q=\sigma_q(u)$, independence of the added noise gives the conditional covariance before coordinate wrapping,
\begin{equation}
    \operatorname{Cov}(\hat{\mathbf x}_q\mid\mathbf x_{0,q})
    =\left[\sigma_q^2+s_{\mathrm{noise}}^2(\hat\sigma_q^2-\sigma_q^2)\right]\mathbf I .
    \label{eq:churn-covariance}
\end{equation}
At $s_{\mathrm{noise}}=1$, this perturbation has the Gaussian law at $\hat\sigma_q$. We set $s_{\mathrm{noise}}=1.003$ during sampling~\cite{karras2022elucidating}.

\paragraph{Step scaling.}
Let $u_k=k/S$ and $\sigma_{q,k}^{(r)}=\Psi_r^{-1}(u_q(u_k))$. We compute $\Delta\sigma_{q,k}^{(r)}=\sigma_{q,k+1}^{(r)}-\sigma_{q,k}^{(r)}$ on the original grid before noise injection. For the lattice and coordinate channels, the anti-annealing multiplier~\cite{veljkovic2026crystalite} compares two schedules on this grid,
\begin{equation}
    a_{q,k}=\max\!\left(1,\frac{|\Delta\sigma_{q,k}^{(\rho_{\mathrm{AA}})}|}
    {|\Delta\sigma_{q,k}^{(\rho)}|}\right),\quad q\in\{y,f\},
    \qquad a_{e,k}=1 .
    \label{eq:step-scale}
\end{equation}
With $\rho=7$ and $\rho_{\mathrm{AA}}=10$, the effective step is $\delta_{q,k}=a_{q,k}(\sigma_{q,k+1}-\hat\sigma_{q,k})$.

Given conditioning inputs $h$, we jointly evaluate the slopes
$\mathbf V_q(\mathbf x,\boldsymbol{\sigma};h)=W_q(\mathbf x_q-D_{\theta,q}(\mathbf x;\boldsymbol{\sigma},h))/\sigma_q$
for all active channels $q\in\mathcal U$. In PXRD-CSP, $h$ includes the fixed element embeddings and $\sigma_e=0$. Algorithm~\ref{alg:sampling} applies $\delta_{q,k}$ in both the prediction and correction steps and uses the final unscaled slope to extrapolate to zero noise.

\begin{algorithm}[htbp]
\caption{Crystal sampling along the asynchronous noise schedule}
\label{alg:sampling}
\begin{algorithmic}[1]
\REQUIRE $D_\theta$, conditioning inputs $h$, active channels $\mathcal U$, noise schedule $\boldsymbol{\sigma}$, number of steps $S$, $S_{\mathrm{churn}}$, $s_{\mathrm{noise}}$.
\STATE Set $u_k=k/S$, $\boldsymbol{\sigma}_k=\boldsymbol{\sigma}(u_k)$ for $k=0,\ldots,S$, and $\chi=\min(S_{\mathrm{churn}}/S,\sqrt{2}-1)$.
\STATE Draw independent $\boldsymbol{\xi}_q\sim\mathcal N(\mathbf 0,\mathbf I)$ and set $\mathbf x_q\gets W_q(\sigma_{q,0}\boldsymbol{\xi}_q)$ for $q\in\mathcal U$.
\FOR{$k=0,\ldots,S-1$}
    \STATE Compute $\hat u_k$ and $\hat{\mathbf x}$ by \cref{eq:churn} at $u_k$ using fresh independent Gaussian noise.
    \STATE Set $\hat{\boldsymbol{\sigma}}_k\gets\boldsymbol{\sigma}(\hat u_k)$ and $\delta_{q,k}\gets a_{q,k}(\sigma_{q,k+1}-\hat\sigma_{q,k})$ using \cref{eq:step-scale}.
    \STATE $\mathbf V^{(1)}\gets\mathbf V(\hat{\mathbf x},\hat{\boldsymbol{\sigma}}_k;h)$.
    \STATE $\mathbf x^{\mathrm{pred}}_q\gets W_q\!\left(\hat{\mathbf x}_q+\delta_{q,k}\mathbf V_q^{(1)}\right)$ for $q\in\mathcal U$.
    \STATE $\mathbf V^{(2)}\gets\mathbf V(\mathbf x^{\mathrm{pred}},\boldsymbol{\sigma}_{k+1};h)$.
    \STATE $\mathbf x_q\gets W_q\!\left(\hat{\mathbf x}_q+\tfrac12\delta_{q,k}(\mathbf V_q^{(1)}+\mathbf V_q^{(2)})\right)$ for $q\in\mathcal U$.
\ENDFOR
\STATE $\mathbf x_q\gets W_q\!\left(\mathbf x_q-\sigma_{q,S}\mathbf V_q^{(2)}\right)$ for $q\in\mathcal U$.
\STATE \textbf{return} Lattice vectors, fractional coordinates, and element labels.
\end{algorithmic}
\end{algorithm}

\subsection{Periodic Geometric Features}
\label{app:geo-details}

\paragraph{Radial and angular features.}
Write the fractional displacement from $i$ to $j$ as a column vector, subtract the nearest integer from each component, and add the shift $\mathbf n$ to obtain $\mathbf d_{ij,\mathbf n}$. For a fixed pair, abbreviate the displacement and distance as $\mathbf d_{\mathbf n}$ and $r_{\mathbf n}$. The radial features use images in
$\mathcal I_{ij}=\{\mathbf n\in\mathbb Z^3:\|\mathbf n\|_\infty\leq24,\ r_{\mathbf n}<r_c,\ (j,\mathbf n)\ne(i,\mathbf 0)\}$.
For $r_c=6\,\text{\AA}$ and $k=0,\ldots,31$, define
\begin{equation}
    A(r)=\tfrac14[1+\cos(\pi r/r_c)]^2,\quad
    b_k(r)=A(r)\exp[-(31r/r_c-k)^2],\quad
    \mathbf v_{\mathbf n}=\frac{\mathbf d_{\mathbf n}}{\sqrt{r_{\mathbf n}^2+(0.5\,\text{\AA})^2}} .
    \label{eq:app-radial}
\end{equation}
Summing over $\mathcal I_{ij}$ gives the radial features $b_{ijk}$ and the first and second moments,
\begin{equation}
    b_{ijk}=\sum_{\mathbf n}b_k(r_{\mathbf n}),\qquad
    \mathbf m_{ijk}=\sum_{\mathbf n}b_k(r_{\mathbf n})\mathbf v_{\mathbf n},\qquad
    \mathbf T_{ij}=\sum_{\mathbf n} A(r_{\mathbf n})\mathbf v_{\mathbf n}\mathbf v_{\mathbf n}^\top .
    \label{eq:app-moments}
\end{equation}
Let $D_i=1+\sum_{j,k}b_{ijk}$, $\mathbf m_{ik}=\sum_j\mathbf m_{ijk}/D_i$, and $\mathbf Q_i=\sum_j\mathbf T_{ij}/D_i$. The contractions $\mathbf m_{ijk}^\top\mathbf G(\mathbf m_{ik}-\mathbf m_{jk})$ and $\langle\mathbf T_{ij},\mathbf G(\mathbf Q_i+\mathbf Q_j)\mathbf G\rangle_F$ relate the pair direction to both local environments.

\paragraph{Gaussian overlap.}
For each image in $\mathcal G_{ij}$, the isotropic term in \cref{eq:gs-overlap} is the inner product of two $L^2$-normalized Gaussian kernels. Completing the square gives the prefactor $(2s_{i,c}s_{j,c}/(s_{i,c}^2+s_{j,c}^2))^{3/2}$. The directional channels use the second moments to adjust the effective variance along the displacement,
\begin{equation}
    p_i(\mathbf v)=
    \frac{(\mathbf G\mathbf v)^\top\mathbf Q_i(\mathbf G\mathbf v)}
         {\max\{\operatorname{tr}(\mathbf Q_i\mathbf G),10^{-4}\}},
    \qquad
    v_{ij,\mathbf n,c}=
    s_{i,c}^2[1+\eta_{i,c}p_i(\mathbf v_{\mathbf n})]
    +s_{j,c}^2[1+\eta_{j,c}p_j(\mathbf v_{\mathbf n})].
    \label{eq:directional-variance}
\end{equation}
The isotropic channels set $\eta_{i,c}=0$. In the directional channels, a learned sigmoid gate modulates the nonnegative coefficient $\eta_{i,c}$ according to $\bar c_{\mathrm{noise}}$.

\subsection{Element Count Predictor}
\label{app:proof-dp}

\paragraph{Masked diffusion.}
Let $\mathcal E=\{z_1,\ldots,z_M\}=\mathcal E_{\mathrm{present}}$. The element count predictor treats the count $c_z$ of each element $z\in\mathcal E$ as a categorical variable. At time $t\in[0,1]$, we independently mask each of these counts with probability $1-t$~\cite{gat2024discrete,sahoo2024simple} and keep $c_z=0$ for $z\notin\mathcal E$. Let $\tilde{\mathbf c}_t$ denote the resulting count vector.

\paragraph{Conditional count distribution.}
A separate Transformer processes element tokens and patches of the PXRD profile. Given $h_t=(\tilde{\mathbf c}_t,t,\mathbf I,\mathcal E,N)$, it assigns a score $\ell_{z,k}$ to each possible count $k$ for element $z$. We set scores inconsistent with the element set or the revealed counts to $-\infty$. We restrict the joint distribution to count vectors with support $\mathcal E$ and total $N$, denoted by $\mathcal K(\mathcal E,N)$ (see Appendix~\ref{app:pxrd-conditions}). With $\tilde\ell_{z,k}$ denoting the log potentials after exponential tilting, we obtain
\begin{equation}
    P_\psi(\mathbf c\mid h_t)=
    \frac{\exp\!\left(\sum_{z\in\mathcal E}\tilde\ell_{z,c_z}\right)}
    {Z_\psi(h_t)}\,\mathbf 1\{\mathbf c\in\mathcal K(\mathcal E,N)\},
    \qquad
    Z_\psi(h_t)=\sum_{\mathbf c\in\mathcal K(\mathcal E,N)}
    \exp\!\left(\sum_{z\in\mathcal E}\tilde\ell_{z,c_z}\right).
    \label{eq:constrained-gibbs}
\end{equation}

\paragraph{Exponential tilting.}
We shift the scores by $\ell_{z,k}\mapsto\ell_{z,k}-\tau k$ and normalize them with a log-softmax over counts for each element. We use bisection to bring the expected total under the independent count distributions close to $N$. The shift subtracts $\tau N$ from every feasible log weight, and the per-element normalizers contribute the same constant to every completion. Both terms cancel in \cref{eq:constrained-gibbs}.

\paragraph{Dynamic programming.}
Let $F_j(s)$ be the log partition function for the first $j$ elements with subtotal $s$~\cite{tarlow2012fast}. Starting with $F_0(0)=0$ and $F_0(s)=-\infty$ for $s>0$, we compute
\begin{equation}
    F_j(s)=\log\sum_{k=0}^s\exp\!\left(F_{j-1}(s-k)+\tilde\ell_{z_j,k}\right),
    \qquad \log Z_\psi(h_t)=F_M(N).
    \label{eq:dp-prefix}
\end{equation}
The recurrence costs $\mathcal O(MN^2)$ per completion. Differentiating $\log Z_\psi(h_t)$ with respect to an allowed log potential gives the corresponding count marginal. Backtracking with independent Gumbel perturbations samples a completion~\cite{papandreou2011perturb}. Maximization in the recurrence followed by deterministic backtracking yields a maximum a posteriori (MAP) completion for the current mask.

\paragraph{Inference.}
Algorithm~\ref{alg:composition} starts with all counts in $\mathcal E$ masked. At each step, the element count predictor remasks a subset of the revealed counts and proposes a joint completion. We use the MAP completion for the first candidate and sample completions for the remaining candidates. We progressively reveal the proposed counts and assign $c_z$ sites to each element $z$ before structural denoising.

\begin{algorithm}[htbp]
\caption{Inference with the element count predictor}
\label{alg:composition}
\begin{algorithmic}[1]
\REQUIRE Profile $\mathbf I$, element set $\mathcal E=\{z_1,\ldots,z_M\}$, atom count $N$, element count predictor $f_\psi$, number of steps $S_{\mathrm{comp}}$, remasking rate $r_{\mathrm{remask}}$, completion mode.
\STATE Mask $\tilde c_z$ for each $z\in\mathcal E$ and set $\tilde c_z=0$ for $z\notin\mathcal E$.
\STATE Set $\bigoplus$ to $\max$ for MAP completion or $\operatorname{logsumexp}$ for stochastic completion.
\FOR{$m=0,\ldots,S_{\mathrm{comp}}-1$}
    \STATE $t_m\gets m/S_{\mathrm{comp}}$, $t_{m+1}\gets(m+1)/S_{\mathrm{comp}}$, $\eta_m\gets r_{\mathrm{remask}}(t_{m+1}-t_m)(1-t_{m+1})$.
    \STATE Remask each revealed count for $z\in\mathcal E$ independently with probability $\eta_m$. Set $t_*\gets t_m(1-\eta_m)$.
    \STATE Compute the masked and tilted log scores $\tilde{\boldsymbol\ell}\gets f_\psi(\tilde{\mathbf c},t_*,\mathbf I,\mathcal E,N)$.
    \STATE Set $F_0(0)\gets0$ and $F_0(s)\gets-\infty$ for $1\le s\le N$.
    \FOR{$j=1,\ldots,M$}
        \STATE $F_j(s)\gets\bigoplus_{k=0}^{s}\big[F_{j-1}(s-k)+\tilde\ell_{z_j,k}\big]$ for $s=0,\ldots,N$.
    \ENDFOR
    \STATE $R\gets N$.
    \FOR{$j=M,\ldots,1$}
        \STATE For $k=0,\ldots,R$, set $\xi_k=0$ in MAP mode or draw independent $\xi_k\sim\mathrm{Gumbel}(0,1)$ in stochastic mode.
        \STATE $\hat c_{z_j}\gets\arg\max_{0\le k\le R}\big[F_{j-1}(R-k)+\tilde\ell_{z_j,k}+\xi_k\big]$.
        \STATE $R\gets R-\hat c_{z_j}$.
    \ENDFOR
    \STATE For each $z\in\mathcal E$ with a masked count, independently set $\tilde c_z\gets\hat c_z$ with probability $(t_{m+1}-t_*)/(1-t_*)$.
\ENDFOR
\STATE \textbf{return} Completed count vector $\tilde{\mathbf c}$.
\end{algorithmic}
\end{algorithm}

\paragraph{Training.}
We draw $t\sim\mathrm{Uniform}[0,1]$ and omit the PXRD input to the element count predictor with probability $0.2$. We minimize the expected conditional negative log-likelihood of the reference counts,
\begin{equation}
    \mathcal L_{\mathrm{comp}}=
    \mathbb E\!\left[\log Z_\psi(h_t)-\sum_{z\in\mathcal E}\tilde\ell_{z,c_z}\right].
    \label{eq:comp-loss}
\end{equation}
We pretrain the element count predictor separately. During joint fine-tuning, we freeze the structure model's PXRD encoder and minimize $\mathcal L_{\mathrm{flow}}+\mathcal L_{\mathrm{comp}}$ on the same minibatches. The denoiser receives the reference element labels during training. We select checkpoints by the validation Top-1 structure match rate.

\section{Experimental Setup and Implementation Details}
\label{app:setup}

\subsection{DiffraCSP Architecture and Optimization}
\label{app:hyperparams}

\paragraph{Twinnite-DiT.}
We train separate models for DNG and PXRD-CSP with the architecture shown in Table~\ref{tab:hyperparams}(a).
Cell tokens pool site features through attention with query and key dimension $d_p=64$.
Each site token combines a 12-dimensional embedding from the 89-element codebook with Fourier features at 32 frequencies per coordinate axis.
The 64-dimensional pair representation combines element projections with radial, angular, and Gaussian overlap features.
We use 32 radial basis functions with a $6\,\text{\AA}$ cutoff and 16 periodic overlap channels (12 isotropic and 4 directional).

\paragraph{PXRD conditioning.}
Each simulated Cu~K$\alpha$ profile contains 850 intensities sampled at $0.1^\circ$ intervals over $2\theta\in[5^\circ,90^\circ)$ and normalized by the maximum intensity.
A one-dimensional convolution with kernel size 30, stride 15, and padding of 15 bins on each side produces 57 overlapping patches.
Cell tokens attend to these patches in every block and site tokens in blocks 4, 8, and 12.
The PXRD encoder uses sinusoidal positional encodings, while the element count predictor learns separate patch and position embeddings.
Both use a dropout rate of 0.1.

\begin{table}[htbp]
\centering
\caption{\textbf{DiffraCSP architecture and training settings.} Warmup is measured in optimizer updates.}
\label{tab:hyperparams}
\label{tab:training-config}
\small
\setlength{\tabcolsep}{2pt}
\renewcommand{\arraystretch}{1.08}
\begin{tabular*}{0.85\linewidth}{@{\extracolsep{\fill}}llcccc@{}}
\toprule
\multicolumn{6}{@{}l}{\textbf{(a) Model architecture}}\\
\midrule
Module & Input tokens & Layers & Width & Heads & MLP width\\
\midrule
Cell stream & 1 lattice token and 8 registers & 14 & 384 & 12 & 1,152\\
Site stream & $N$ atomic sites & 14 & 512 & 8 & 1,536\\
PXRD encoder & 57 patches & 6 & 384 & 12 & 1,024\\
Element count predictor & 57 patches and 118 element tokens & 4 & 256 & 8 & 1,024\\
\bottomrule
\end{tabular*}

\smallskip
\begin{tabular*}{0.85\linewidth}{@{\extracolsep{\fill}}lcccccc@{}}
\toprule
\multicolumn{7}{@{}l}{\textbf{(b) Optimization by training stage}}\\
\midrule
Stage & Batch (MP-20) & Max. updates & Warmup & Base learning rate & Weight decay & EMA decay\\
\midrule
DNG & 128 & 600,000 & 3,000 & $10^{-4}$ & 0.03 & 0.9999\\
Exact Counts & 128 & 500,000 & 3,000 & $10^{-4}$ & 0.03 & 0.9999\\
Predictor pretraining & 2,048 & 200,000 & 2,500 & $2\times10^{-4}$ & 0.01 & ---\\
Joint fine-tuning & 128 & 100,000 & 2,500 & $10^{-5}$ & 0.01 & 0.999\\
\bottomrule
\end{tabular*}
\end{table}

\paragraph{Optimization.}
We use random seed 42 throughout training.
At each stage, the learning rate increases linearly to the base rate in Table~\ref{tab:training-config}(b) and then decays to $1\%$ of its peak following a cosine schedule.
In the structure model, we apply Muon with momentum 0.95 to weight matrices with at least 16 rows and 16 columns in the Transformer blocks and output modulation layers.
We use AdamW with $(\beta_1,\beta_2)=(0.9,0.95)$ for the remaining parameters and clip the global gradient norm at 1.0.
For evaluation, we use an exponential moving average (EMA) of the denoiser weights.

\paragraph{Fine-tuning.}
Under \emph{Elements + $N$}, we initialize the denoiser with the weights learned under \emph{Exact Counts} and pretrain the element count predictor separately.
We freeze the denoiser's PXRD encoder and jointly fine-tune the denoiser and the predictor by minimizing $\mathcal L_{\mathrm{flow}}+\mathcal L_{\mathrm{comp}}$ on the same minibatches (see Appendix~\ref{app:proof-dp}).

\subsection{Channel Losses and Sampling}
\label{app:training-details}

\paragraph{Data augmentation and noise schedules.}
We apply the same random permutation to the rows of $\mathbf f$ and $\mathbf A$ and translate all sites by a common vector $\mathbf t\sim\mathrm{Uniform}([0,1)^3)$ modulo one.
We draw one base noise level per crystal by stratified sampling (see Appendix~\ref{app:proof-mobius}) and use \cref{eq:mobius-schedule} to obtain the channel noise levels.
For DNG, we set $(\gamma_y,\gamma_f,\gamma_e)=(1.15,1,1.45)$.
PXRD-CSP retains the lattice and coordinate schedules with $\sigma_e=0$.

\paragraph{Channel losses.}
For a minibatch of $B_{\mathrm{train}}$ crystals, let $N_{\mathrm{tot}}=\sum_{b=1}^{B_{\mathrm{train}}}N_b$ denote the total number of sites and $z_{bi}$ the element at site $i$ in crystal $b$.
For each active channel $q\in\mathcal U$, \cref{eq:prelim-coefficients} gives $w_{b,q}=\sigma_{b,q}^{-2}+\sigma_{\mathrm{data}}^{-2}$ with $\sigma_{\mathrm{data}}=0.30$.
Setting $M_y=6B_{\mathrm{train}}$ and $M_f=M_e=N_{\mathrm{tot}}$ in \cref{eq:channel-denoising} yields the three channel losses in \cref{eq:train-loss},
\begin{equation}
\begin{aligned}
\mathcal L_y &=
\frac{1}{6B_{\mathrm{train}}}\sum_b w_{b,y}
\left\|D_{\theta,y}^{(b)}-\mathbf y_b\right\|_2^2,\\
\mathcal L_f &=
\frac{1}{N_{\mathrm{tot}}}\sum_b w_{b,f}\sum_{i=1}^{N_b}
\left\|W_f\!\left(D_{\theta,f}^{(b,i)}-(\mathbf f_{bi}-\tfrac12)\right)\right\|_2^2,\\
\mathcal L_e &=
\frac{1}{N_{\mathrm{tot}}}\sum_b w_{b,e}\sum_{i=1}^{N_b}
\left\|D_{\theta,e}^{(b,i)}-\mathbf P_{z_{bi}}\right\|_2^2.
\end{aligned}
\label{eq:channel-losses}
\end{equation}
Here $W_f(a)=a-\lfloor a+\tfrac12\rfloor$ wraps each coordinate residual into $[-\tfrac12,\tfrac12)$.
We use $(\lambda_y,\lambda_f,\lambda_e)=(5,50,1)$ for DNG and $(\lambda_y,\lambda_f)=(5,50)$ for PXRD-CSP.

\paragraph{Sampling.}
Under \emph{Elements + $N$}, we run the element count predictor for eight steps with $r_{\mathrm{remask}}=1$ as described in Algorithm~\ref{alg:composition}.
For both tasks, Algorithm~\ref{alg:sampling} uses 25 Heun steps (50 denoiser evaluations) with $(\sigma_{\min},\sigma_{\max},\rho)=(0.002,80,7)$.
We set $S_{\mathrm{churn}}=10$ and $s_{\mathrm{noise}}=1.003$ for noise injection and $\rho_{\mathrm{AA}}=10$ for anti-annealing of the lattice and fractional coordinates.
The main experiments use sampling seed 42.
Figure~\ref{fig:sensitivity} reports the mean and sample standard deviation of S.U.N.\ across seeds 42, 43, and 44.

\subsection{PXRD-Bench Splits}
\label{app:datasets}

PXRD-Bench~\citep{woo2026pxrdbench} defines compositions by reduced formulas and structural prototypes by space group, primitive-cell site count, and anonymized per-element multisets of Wyckoff orbits.
The benchmark uses a symmetry tolerance of $0.1\,\text{\AA}$ and constructs three OOD splits in sequence, keeping each group of structurally similar crystals intact.

\begin{enumerate}[leftmargin=1.6em,itemsep=1pt,parsep=0pt,topsep=3pt]
\item \textbf{Prototype OOD} (18,523 test structures). Each test prototype is absent from training, while every associated formula occurs with a different prototype in the training set.
\item \textbf{Composition OOD} (19,735 test structures). After excluding formulas assigned to Prototype OOD, the benchmark holds out formulas whose associated prototypes all occur with other formulas in training.
\item \textbf{Pair OOD} (19,836 test structures). Both the formula and the prototype occur in training, but their pairing is unseen.
\end{enumerate}

The benchmark randomly assigns structural similarity groups from the remaining pool to the IID validation and test sets.
The final training and IID test sets contain 4,107,627 and 19,710 structures, respectively.

\subsection{Baseline Configurations and Evaluation}
\label{app:baselines}

\subsubsection{De Novo Crystal Generation}
\label{app:baselines-dng}

\paragraph{Equivariant graph models.}
For DNG, DiffCSP~\citep{jiao2023diffcsp} applies Gaussian diffusion to the lattice matrix and one-hot element vectors, with wrapped Gaussian diffusion on fractional coordinates.
Its CSPNet denoiser encodes pairwise fractional displacements with Fourier features.
FlowMM~\citep{miller2024flowmm} represents elements as analog bits and learns a Riemannian flow over these bits, fractional coordinates on the torus, and lattice lengths and angles.
Anti-annealing rescales the lattice and coordinate velocities during sampling.
MatterGen~\citep{zeni2025mattergen} uses a modified GemNet-dT to reverse masked diffusion over element labels and continuous diffusion over fractional coordinates and a symmetric lattice matrix.
Its lattice prior is centered on a cubic cell whose edge length scales as $N^{1/3}$.

\paragraph{Transformer-based generators.}
CrystalDiT~\citep{yi2025crystaldit} concatenates normalized period and group indices with fractional coordinates at each site.
On MP-20, self-attention jointly processes three normalized lattice vectors and a sequence padded to 20 sites.
ADiT~\citep{joshi2025adit} uses flow matching to train a Transformer on per-atom latent vectors from a frozen variational autoencoder.
The decoder recovers element labels, fractional coordinates, and lattice parameters.
Crystalite~\citep{veljkovic2026crystalite} combines PCA-compressed subatomic embeddings with Fourier features of fractional coordinates and encodes the lower-triangular lattice matrix as a separate token.
Its DNG model shares an edge-based attention bias across layers and weights the element, coordinate, and lattice losses by 1, 50, and 5, respectively.

\paragraph{Validity and distributional fidelity.}
Following the Crystalite protocol~\citep{veljkovic2026crystalite}, we assess compositional validity with SMACT on 10,000 generated crystals per model.
Structural validity requires a unit-cell volume of at least $0.1\,\text{\AA}^3$, lattice angles in $(50^\circ,130^\circ)$, and interatomic distances of at least $0.5\,\text{\AA}$.
For crystals passing both checks, we compare the distributions of mass density and arity (number of distinct elements) with those of the MP-20 validation set using the Wasserstein-1 distance ($W_1$).

\paragraph{Diversity and stability.}
Uniqueness measures the fraction of distinct structures, while novelty measures the fraction absent from the MP-20 training set.
We identify structural matches using StructureMatcher with the DNG tolerances in Section~\ref{sec:exp_setup}.
We jointly relax lattice vectors and atomic positions for 200 FIRE steps using NequIP-OAM-L.
A crystal is stable if its relaxed energy lies at most $0.1\,\text{eV/atom}$ above the reference convex hull.
We retain the first occurrence of each novel structure and report the retained set (U.N.) and its stable subset (S.U.N.) as percentages of all generated crystals.

\paragraph{Sampling efficiency.}
Following \citet{veljkovic2026crystalite}, we measure the wall-clock time to generate 1,000 crystals on a single NVIDIA H100 GPU. We run DiffraCSP in FP32 with the largest sampling batch that fits in GPU memory.

\begin{table*}[!tb]
\centering
\caption{\textbf{De novo generation on MP-20.} We evaluate 10,000 samples per model and report standard sampling times in seconds per 1,000 crystals. Bold and underlined values indicate the best and second-best results in each column.}
\label{app:dng_table}
\small
\renewcommand{\arraystretch}{1.05}  %
\setlength{\tabcolsep}{1.2pt}
\begin{tabular*}{0.92\textwidth}{@{\extracolsep{\fill}}lcccccccccc@{}}
\toprule
& \multicolumn{2}{c}{Quality  (\%)} & \multicolumn{3}{c}{Diversity (\%)} & \multicolumn{2}{c}{Stability (\%)} & \multicolumn{2}{c}{Distribution} & Time/1k \\
\cmidrule(lr){2-3}\cmidrule(lr){4-6}\cmidrule(lr){7-8}\cmidrule(lr){9-10}\cmidrule(l){11-11}
Model & Struct.$\uparrow$ & Comp.$\uparrow$ & Unique$\uparrow$ & Novel$\uparrow$ & U.N.$\uparrow$ & Stable$\uparrow$ & S.U.N.$\uparrow$ & $W_1(\rho)\downarrow$ & $W_1(\mathrm{arity})\downarrow$ & (s)$\downarrow$ \\
\midrule
FlowMM      & 93.03 & 83.15 & 97.44 & 85.00 & 83.99 & 46.05 & 31.64 & 1.389 & \textbf{0.075} & 1,560 \\
CrystalDiT  & 77.82 & 67.28 & 90.88 & 59.33 & 56.86 & \textbf{83.41} & 41.70 & 0.202 & 0.171 & 73.72 \\
DiffCSP     & \textbf{99.93} & 82.10 & 96.90 & \underline{89.53} & \underline{87.89} & 50.28 & 38.60 & 0.192 & 0.344 & 237 \\
MatterGen   & \underline{99.78} & \underline{83.72} & \textbf{98.10} & \textbf{91.14} & \textbf{90.26} & 51.70 & 42.29 & 0.088 & 0.184 & 2,639 \\
ADiT        & 99.52 & \textbf{90.15} & 90.25 & 59.80 & 56.91 & \underline{76.90} & 36.76 & 0.231 & \underline{0.089} & 84.81 \\
Crystalite  & 99.61 & 81.72 & 95.24 & 79.30 & 77.33 & 69.72 & \textbf{47.49} & \textbf{0.051} & 0.127 & \underline{22.36} \\
\midrule
\textbf{DiffraCSP} & 99.55 & 81.49 & \underline{97.82} & 86.73 & 85.65 & 56.55 & \underline{42.68} & \underline{0.087} & 0.116 & \textbf{6.4} \\
\bottomrule
\end{tabular*}
\end{table*}

\subsubsection{Structure Solution from Powder Diffraction}
\label{app:baselines-pxrd}

\paragraph{Profile-based models.}
Crystalyze~\citep{riesel2024crystalyze} pairs a convolutional encoder for 8,500-bin PXRD profiles with a GemNet-T structure decoder.
During training, Crystalyze randomly selects one of four Caglioti broadening settings per profile and adds background noise derived from RRUFF patterns.
PXRDGen~\citep{li2025pxrdgen} processes 7,500-bin profiles over $2\theta\in[5^\circ,80^\circ]$.
Its convolutional encoder is pretrained contrastively on the PXRD-Bench training set and then optimized jointly with the diffusion model.

\paragraph{Reflection and peak encoders.}
RealPXRD-Solver~\citep{li2026realpxrd} converts a 750-bin profile over $2\theta\in[5^\circ,80^\circ]$ into a Bragg stick pattern.
A Transformer encodes the reflections to condition CSPNet.
XRDiff~\citep{segal2026xrdiff} retains up to 20 of the strongest peaks from an 850-bin profile over $2\theta\in[5^\circ,90^\circ]$.
It conditions CSPNet on peak position, intensity, width, and prominence through feature-wise linear modulation.
Bragglite~\citep{woo2026pxrdbench} encodes up to 128 peaks with a Transformer.
It adds distinct positional embeddings to eight copies of the pooled representation and prepends the resulting context tokens to the Crystalite sequence.
Under \emph{Elements + $N$}, XRDiff predicts the element at each site, while Bragglite jointly denoises element embeddings and geometry and restricts decoding to the supplied elements.

\paragraph{Structure recovery.}
To assess the contribution of diffraction data, we include DiffCSP on MP-20 and Crystalite on both benchmarks as composition-only baselines.
The baseline implementations and dataset-specific settings follow PXRD-Bench~\citep[Appendix~D]{woo2026pxrdbench}.
We evaluate all methods on the same test splits with 20 candidate structures per simulated pattern.
For $k\in\{1,20\}$, the Top-$k$ match rate is the percentage of patterns for which at least one of the first $k$ candidates matches the reference structure under the PXRD-CSP tolerances in Section~\ref{sec:exp_setup}.

\section{Additional Results and Visualizations}
\label{app:results}

\subsection{Ablation and Sensitivity Analysis}
\label{app:ablation_res}

\subsubsection{Geometry and Noise Schedules}
\label{app:ablation-geometry}

The noise schedules in Table~\ref{tab:ablation_arch} differ in the relative noise levels of the three channels.
For $0<u<1$, the default, synchronous, and reversed schedules satisfy $\sigma_e<\sigma_y<\sigma_f$, $\sigma_e=\sigma_y=\sigma_f$, and $\sigma_f<\sigma_y<\sigma_e$, respectively.
The geometry variants remove either the periodic Gaussian overlaps and their site aggregates or the noise gates in geometric attention.

\begin{table}[!ht]
\centering
\caption{\textbf{Full DNG results for the geometry and noise schedule ablations.}}
\label{tab:ablation_extended}
\small
\renewcommand{\arraystretch}{1.08}
\setlength{\tabcolsep}{2pt}
\begin{tabular*}{0.95\linewidth}{@{\extracolsep{\fill}}lccccccccc@{}}
\toprule
Model variant & Struct.\,$\uparrow$ & Comp.\,$\uparrow$ & Unique\,$\uparrow$ & Novel\,$\uparrow$ & U.N.\,$\uparrow$ & Stable\,$\uparrow$ & S.U.N.\,$\uparrow$ & $W_1(\rho)$\,$\downarrow$ & $W_1(\mathrm{arity})$\,$\downarrow$ \\
\midrule
Full DiffraCSP & 99.55 & \textbf{81.49} & 97.82 & 86.73 & 85.65 & \textbf{56.55} & \textbf{42.68} & 0.0875 & \textbf{0.1158} \\
\quad -w/o Gaussian Overlap & 99.60 & 79.01 & 98.40 & 91.35 & 90.52 & 48.63 & 39.47 & 0.1445 & 0.1473 \\
\quad -w/ Equal Noise Levels & 99.55 & 80.42 & 98.22 & 91.82 & 90.87 & 47.05 & 38.43 & \textbf{0.0578} & 0.2135 \\
\quad -w/ Reversed Order & \textbf{99.81} & 80.17 & 98.43 & \textbf{92.42} & \textbf{91.56} & 46.39 & 38.39 & 0.0872 & 0.2432 \\
\quad -w/o Noise Gating & 99.36 & 80.02 & \textbf{98.59} & 91.61 & 90.85 & 46.63 & 37.87 & 0.0844 & 0.1794 \\
\bottomrule
\end{tabular*}
\end{table}

\paragraph{Stability among unique and novel crystals.}
As shown in Table~\ref{tab:ablation_extended}, the stable fraction within this subset ($\mathrm{S.U.N.}/\mathrm{U.N.}$) falls from $49.8\%$ for DiffraCSP to $41.7$--$43.6\%$ for the variants, outweighing their gains in U.N.

\subsubsection{Exploration and Geometric Refinement}
\label{app:inference-ablations}

To compare the active channels in Table~\ref{tab:inference_ablation}, we track when their noise levels reach the data scale $d=\sigma_{\mathrm{data}}$, at which $c_{\mathrm{skip}}(d)=1/2$.
Solving $\sigma_q(t_q)=\Psi_\rho^{-1}(u_q(t_q))=d$ gives the crossing time $t_q$ and the first corrector step $j_q$ with $\sigma_q\leq d$,
\begin{equation}
v=\Psi_\rho(d),\qquad
    t_q=\frac{v}{v+\gamma_q(1-v)},\qquad
    j_q=\lceil S t_q\rceil .
\label{eq:inference-threshold}
\end{equation}
The default schedule gives $(j_e,j_y,j_f)=(16,17,18)$.
To synchronize denoising in Table~\ref{tab:inference_ablation}, we set $\gamma_q=1$ for each active channel of the model trained with the default asynchronous schedule. All three channels then reach $d$ at step 18 in DNG.
In PXRD-CSP, the element embeddings are fixed and $\sigma_e=0$, so only the lattice crossing shifts.

Stochastic churn moves the state back along the joint noise schedule to $\hat u\leq u$.
We recompute all noise levels at $\hat u$ and perturb each active channel independently.
Before coordinate wrapping, the variance per component is $s_{\mathrm{noise}}^2[\sigma_q^2(\hat u)-\sigma_q^2(u)]$.
With $S_{\mathrm{churn}}=0$, $\hat u=u$ and this variance vanishes, leaving initialization as the only source of randomness for a given input.

For head $a$ in layer $\ell$, the geometric gate satisfies $\partial g_{\ell,a}/\partial\bar c_{\mathrm{noise}}=-\kappa_{\ell,a}g_{\ell,a}(1-g_{\ell,a})<0$ with $\kappa_{\ell,a}>0$.
Let $\mathcal T$ collect the predictor and corrector times $(\hat u_k,u_{k+1})$, counting repeated evaluations.
Minimizing the squared deviation from the gate values at these times gives the best constant approximation for each head,
\begin{equation}
\bar g_{\ell,a}
    =\underset{z\in\mathbb R}{\arg\min}\,
      \sum_{t\in\mathcal T}\bigl(g_{\ell,a}(t)-z\bigr)^2
    =\frac{1}{2S}\sum_{k=0}^{S-1}
    \bigl[g_{\ell,a}(\hat u_k)+g_{\ell,a}(u_{k+1})\bigr].
\label{eq:inference-gate-mean}
\end{equation}
The constant preserves the mean gate value while increasing the coefficient at high noise and decreasing it at low noise.

We stop refining the lattice after corrector step $j_y=17$ and reuse the clean lattice estimate $\mathbf y^\star=\widehat{\mathbf y}_0^{(j_y)}$ for both prediction and correction in the final eight steps.
At the same noisy state, the change in the lattice slope is
\begin{equation}
\mathbf V_y^\star-\mathbf V_y
    =\frac{\mathbf x_y-\mathbf y^\star}{\sigma_y}
     -\frac{\mathbf x_y-\widehat{\mathbf y}_0}{\sigma_y}
    =\frac{\widehat{\mathbf y}_0-\mathbf y^\star}{\sigma_y}.
\label{eq:inference-lattice-target}
\end{equation}
The noisy lattice still evolves, but subsequent changes in atomic positions no longer affect its target.
For a reflection with Miller indices $\mathbf h$, the interplanar spacing satisfies $d_{\mathbf h}^{-2}=\mathbf h^\top\mathbf G^{-1}\mathbf h$.
A small correction to the metric can therefore shift a diffraction peak even if each atom retains the same neighbors.

\subsubsection{Sensitivity to Sampling Parameters}
\label{app:sampling-sensitivity}

\paragraph{Noise injection across step counts.}
Since $\gamma_f=1$, churn raises the coordinate noise level to $\min\{(1+\chi)\sigma_f(u),\sigma_{\max}\}$.
Before wrapping, the perturbation $\Delta x_f$ of one coordinate component has relative variance
\begin{equation}
    \chi=\min\!\left\{\frac{S_{\mathrm{churn}}}{S},\sqrt{2}-1\right\},
    \qquad
    \eta(u)=\frac{\operatorname{Var}(\Delta x_f\mid\mathbf x,u)}{\sigma_f^2(u)}
      =s_{\mathrm{noise}}^2\!\left[
        \min\!\left\{1+\chi,\frac{\sigma_{\max}}{\sigma_f(u)}\right\}^{2}-1\right].
    \label{eq:effective-churn}
\end{equation}
When neither cap is active, solving for the churn strength at fixed relative variance gives
\begin{equation}
    \eta=s_{\mathrm{noise}}^2(2\chi+\chi^2)
    \quad\Longrightarrow\quad
    S_{\mathrm{churn}}=S\left(\sqrt{1+\eta/s_{\mathrm{noise}}^2}-1\right).
    \label{eq:churn-scaling}
\end{equation}
Maintaining the same $\eta$ in this regime requires $S_{\mathrm{churn}}\propto S$.
Once $\chi$ saturates, increasing $S_{\mathrm{churn}}$ leaves $\hat u$ and all noise levels unchanged.
The 16 settings in Figure~\ref{fig:sensitivity} therefore yield 13 distinct $(S,\chi)$ pairs.
For each seed, we average the difference in S.U.N.\ between $\rho_{\mathrm{AA}}=5$ and sampling without anti-annealing over these pairs. We report the mean and sample standard deviation across seeds.

\paragraph{Timing of geometric refinement.}
The EDM grid with $\rho=7$ is finer at low noise~\citep{karras2022elucidating}.
Anti-annealing~\citep{veljkovic2026crystalite} rescales geometric steps using a second power-law schedule with exponent $r=\rho_{\mathrm{AA}}>0$.
Let $M=\sigma_{\max}$, $m=\sigma_{\min}$ and $b_r=1-(m/M)^{1/r}$.
The rate of decrease $D_r$ at channel progress $v$ and the ratio $R=D_r/D_\rho$ satisfy
\begin{equation}
    D_r(v)=-\frac{\mathrm d}{\mathrm dv}\Psi_r^{-1}(v)
          =M r b_r(1-b_r v)^{r-1},
    \qquad
    \frac{\mathrm d}{\mathrm dv}\log R(v)
    =\frac{(\rho-1)b_\rho}{1-b_\rho v}-\frac{(r-1)b_r}{1-b_r v}.
    \label{eq:aa-rate-ratio}
\end{equation}
For $r\ne\rho$, the logarithmic derivative has an affine numerator and positive denominator, so $R$ has at most one turning point.
With $L=\log(M/m)$, $D_r(0)=M\int_0^L e^{-t/r}\,\mathrm dt$ increases with $r$ and $D_r(1)=m\int_0^L e^{t/r}\,\mathrm dt$ decreases.
Thus $R(0)<1<R(1)$ for $r<\rho$, with the inequalities reversed for $r>\rho$.
In either case $R$ crosses one exactly once.
Integrating over the original grid $v_k=u_q(k/S)$ for $q\in\{y,f\}$ gives
\begin{equation}
    a_{q,k}=\max\!\left\{1,\,
       \frac{\int_{v_k}^{v_{k+1}} R(v)D_\rho(v)\,\mathrm dv}
            {\int_{v_k}^{v_{k+1}} D_\rho(v)\,\mathrm dv}\right\}.
    \label{eq:aa-step-average}
\end{equation}
These weighted averages exceed one on later intervals for $r<\rho$ and earlier intervals for $r>\rho$.
At $r=\rho$, all multipliers equal one, disabling anti-annealing.
On the default sampling grid, the lattice and coordinate multipliers peak at steps 21 and 22, respectively, for $r=5$. For $r=10$, both peak at the first step.

\subsubsection{Effect of Anti-Annealing}
\label{app:aa-comparison}

\begin{table}[htbp]
\centering
\caption{\textbf{DNG performance at two anti-annealing exponents.}}
\label{tab:aa-comparison}
\small
\renewcommand{\arraystretch}{1.08}
\setlength{\tabcolsep}{1.2pt}
\begin{tabular*}{0.85\linewidth}{@{\extracolsep{\fill}}lccccccccc@{}}
\toprule
$\rho_{\mathrm{AA}}$ & Struct.\,$\uparrow$ & Comp.\,$\uparrow$ & Unique\,$\uparrow$ & Novel\,$\uparrow$ & U.N.\,$\uparrow$ & Stable\,$\uparrow$ & S.U.N.\,$\uparrow$ & $W_1(\rho)$\,$\downarrow$ & $W_1(\mathrm{arity})$\,$\downarrow$ \\
\midrule
5 & 99.33 & 80.51 & \textbf{98.15} & \textbf{88.22} & \textbf{87.14} & 55.50 & \textbf{43.12} & 0.1514 & 0.1337 \\
10 & \textbf{99.55} & \textbf{81.49} & 97.82 & 86.73 & 85.65 & \textbf{56.55} & 42.68 & \textbf{0.0875} & \textbf{0.1158} \\
\bottomrule
\end{tabular*}
\end{table}

As shown in Table~\ref{tab:aa-comparison}, the gain in S.U.N.\ at $\rho_{\mathrm{AA}}=5$ stems primarily from an increase in U.N., with little change in the stable fraction of this subset.
At low noise, TDiT gives greater weight to element-adaptive periodic Gaussian overlaps.
Amplifying geometric updates in this regime can refine interatomic distances within local coordination motifs while preserving distinct arrangements of these motifs across the crystal.

At $\rho_{\mathrm{AA}}=10$, early lattice updates affect mass density through changes in cell volume.
While element identities are still uncertain, site tokens attend to the updated cell tokens, allowing changes in the lattice to influence subsequent element predictions.
This interaction may help explain the smaller $W_1$ distances to MP-20 for both mass density and arity.

\subsection{Qualitative Results}
\label{app:qualitative}

\begin{figure}[!ht]
    \centering
    \includegraphics[width=\linewidth]{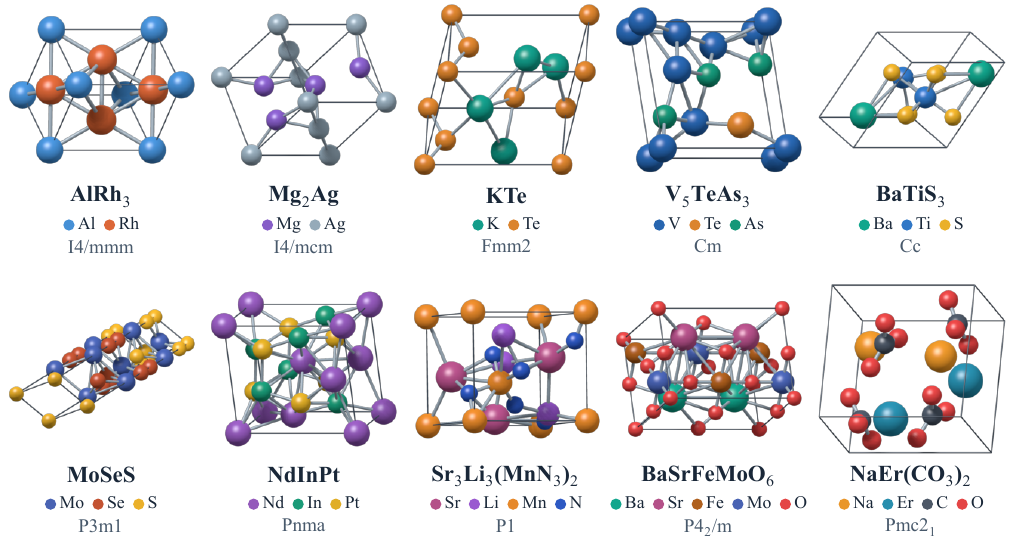}
    \caption{\textbf{De novo crystal generation.} Each unit cell is annotated with its chemical formula, element colors, and space group.}
    \label{fig:case-dng}
\end{figure}

Figure~\ref{fig:case-dng} shows ten generated crystals. Figures~\ref{fig:case-mp20}--\ref{fig:case-composition} compare PXRD-CSP predictions for ten crystals per test set. Each PXRD-CSP row shows the reference structure alongside predictions under \emph{Exact Counts} and \emph{Elements + $N$}. The rightmost panel overlays their normalized PXRD profiles in gray, solid blue, and dashed orange, respectively.

\subsubsection{De Novo Crystal Generation}
\label{app:dng_cases}

The generated crystals range from binary compounds such as $\mathrm{AlRh_3}$ and $\mathrm{Mg_2Ag}$ to the five-element compound $\mathrm{BaSrFeMoO_6}$. Both binary examples are tetragonal, with space groups $I4/mmm$ and $I4/mcm$, respectively.

\subsubsection{In-Distribution PXRD-CSP}
\label{app:pxrd_iid}

\begin{figure}[!ht]
    \centering
    \includegraphics[width=\linewidth,height=0.81\textheight,keepaspectratio]{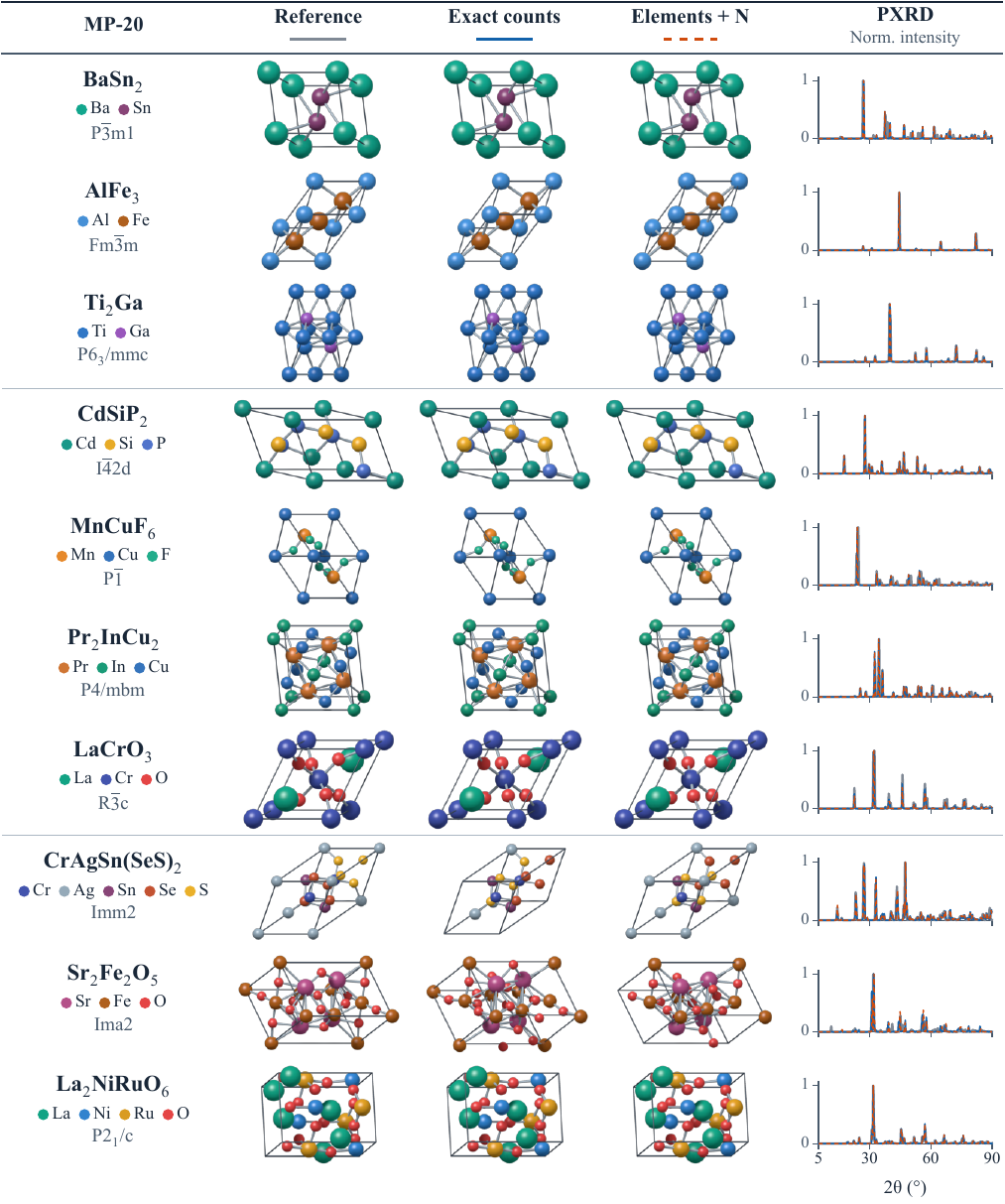}
    \caption{\textbf{PXRD-CSP on MP-20.} Ten reference structures and their predictions under the two composition inputs. The profiles at right compare peak positions and relative intensities over $2\theta\in[5^\circ,90^\circ]$.}
    \label{fig:case-mp20}
\end{figure}

\begin{figure}[!ht]
    \centering
    \includegraphics[width=\linewidth,height=0.88\textheight,keepaspectratio]{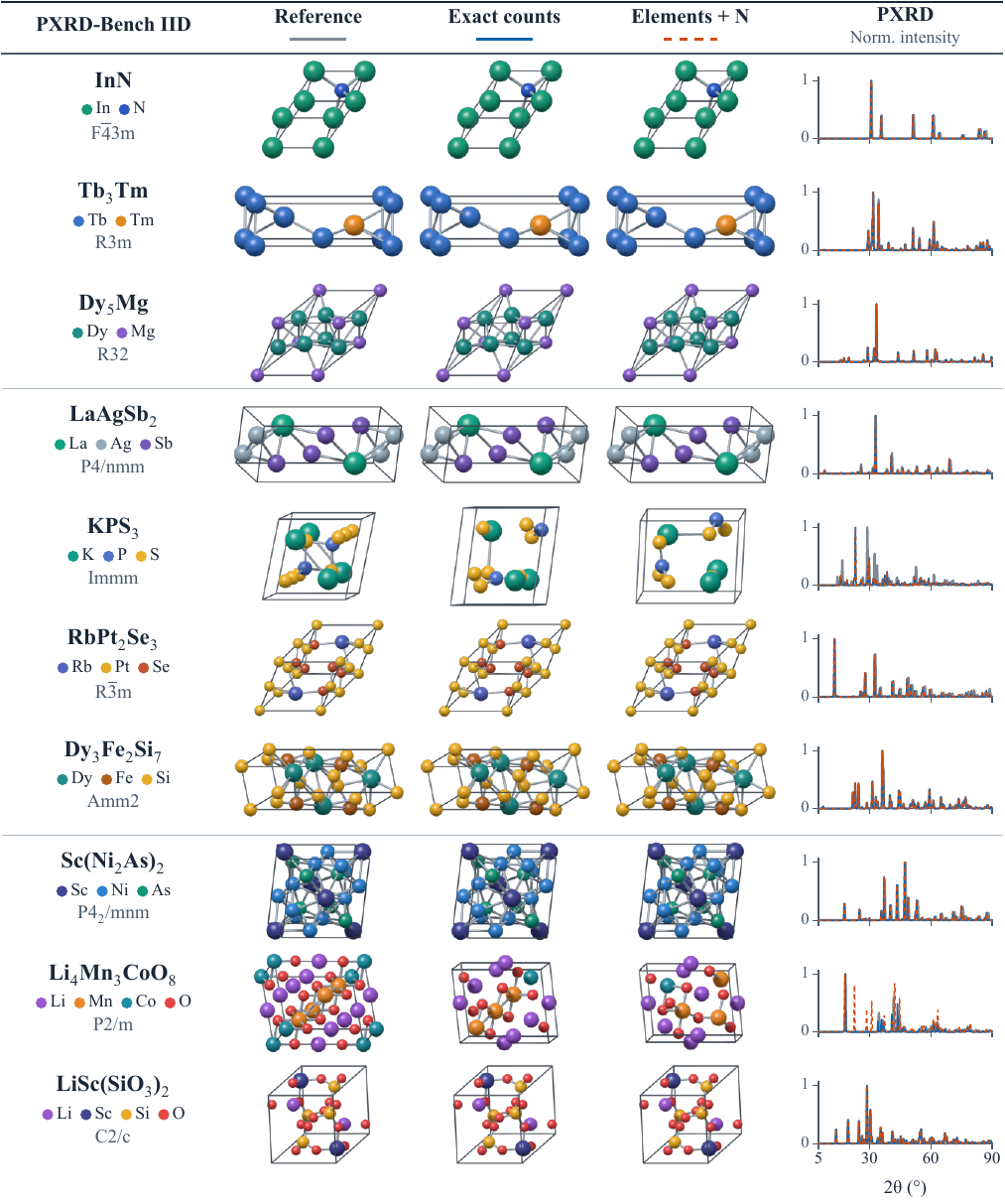}
    \caption{\textbf{PXRD-Bench IID.} The profiles for $\mathrm{InN}$ and $\mathrm{LaAgSb_2}$ agree closely across the three structures. Differences in peak intensity are more pronounced for $\mathrm{KPS_3}$ and $\mathrm{Li_4Mn_3CoO_8}$.}
    \label{fig:case-iid}
\end{figure}

Figures~\ref{fig:case-mp20} and~\ref{fig:case-iid} show predictions on MP-20 and PXRD-Bench IID, respectively. For $\mathrm{BaSn_2}$, the three profiles overlap closely. For $\mathrm{Li_4Mn_3CoO_8}$, both predictions show changes in atomic arrangement and substantial shifts in relative peak intensities.

\subsubsection{Out-of-Distribution PXRD-CSP}
\label{app:pxrd_ood}

\begin{figure}[!ht]
    \centering
    \includegraphics[width=\linewidth,height=0.81\textheight,keepaspectratio]{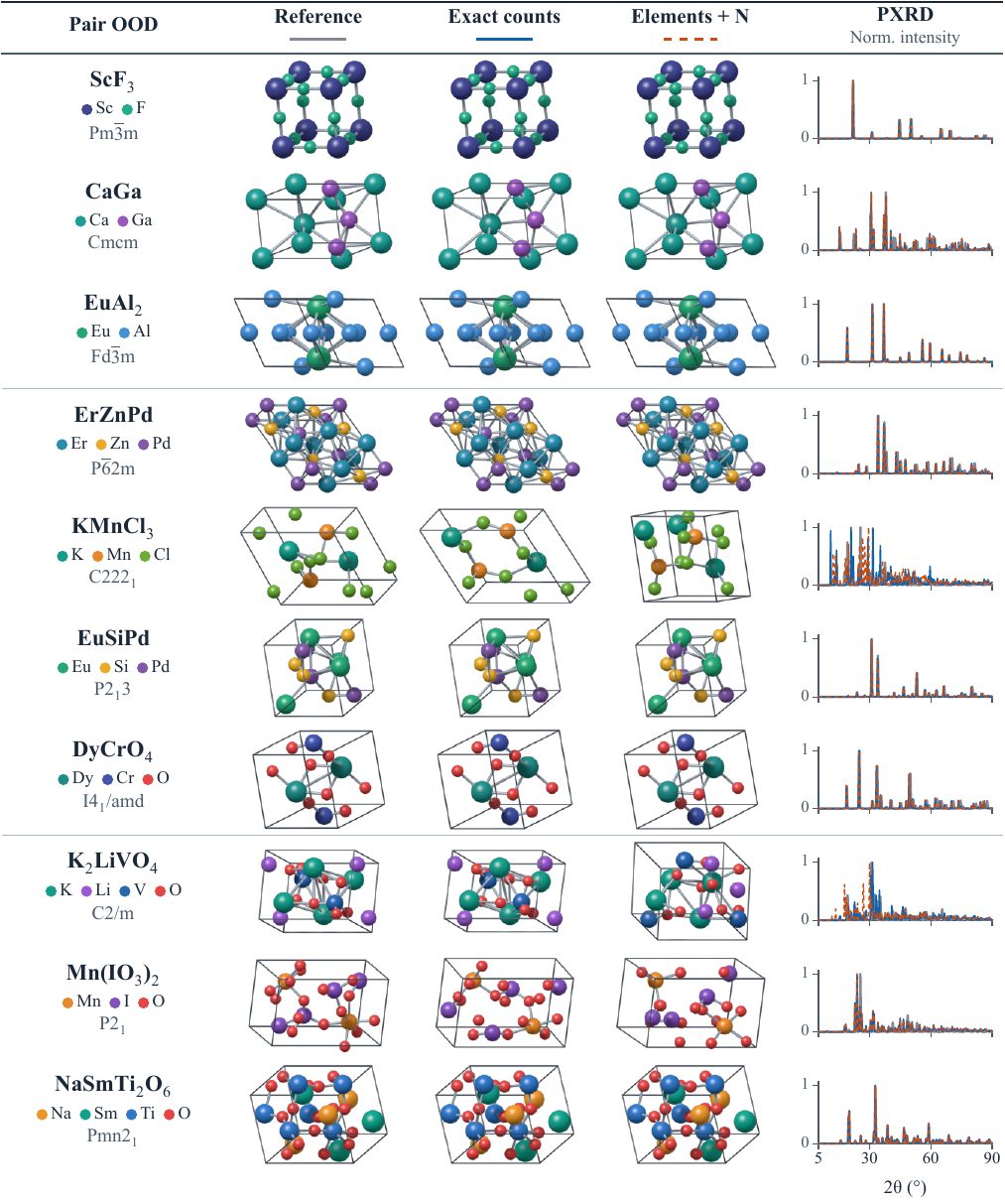}
    \caption{\textbf{Pair OOD.} Each composition and prototype occurs separately in training. The combinations shown here are held out. The predicted profiles for $\mathrm{EuAl_2}$ closely follow the reference across the angular range.}
    \label{fig:case-pair}
\end{figure}

\begin{figure}[htbp]
    \centering
    \includegraphics[width=\linewidth,height=0.88\textheight,keepaspectratio]{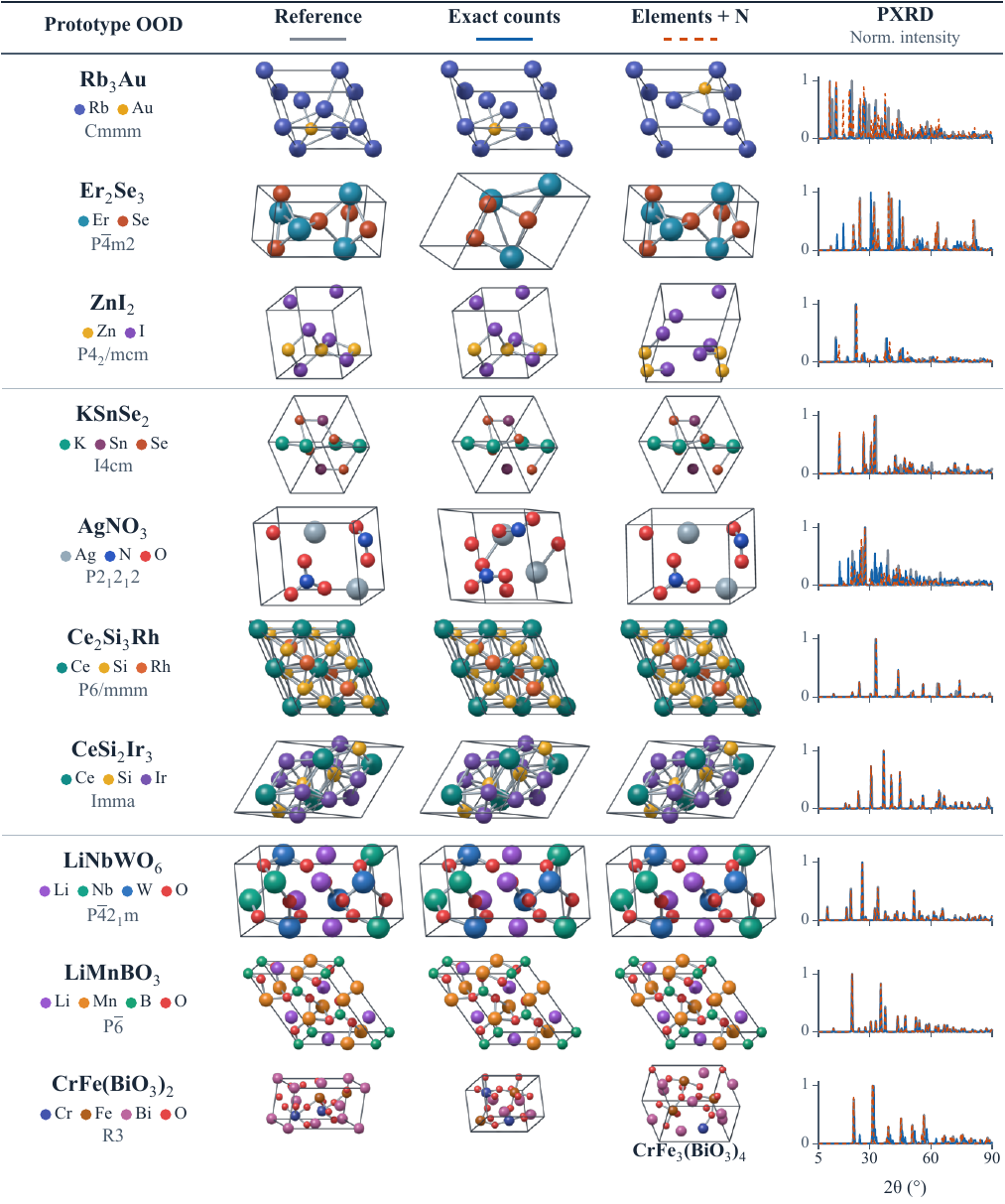}
    \caption{\textbf{Prototype OOD.} The structural prototypes shown here are absent from the training set. For $\mathrm{LiNbWO_6}$ and $\mathrm{LiMnBO_3}$, DiffraCSP closely reproduces the atomic arrangements and PXRD profiles under both input settings.}
    \label{fig:case-prototype}
\end{figure}

\begin{figure}[!ht]
    \centering
    \includegraphics[width=\linewidth,height=0.88\textheight,keepaspectratio]{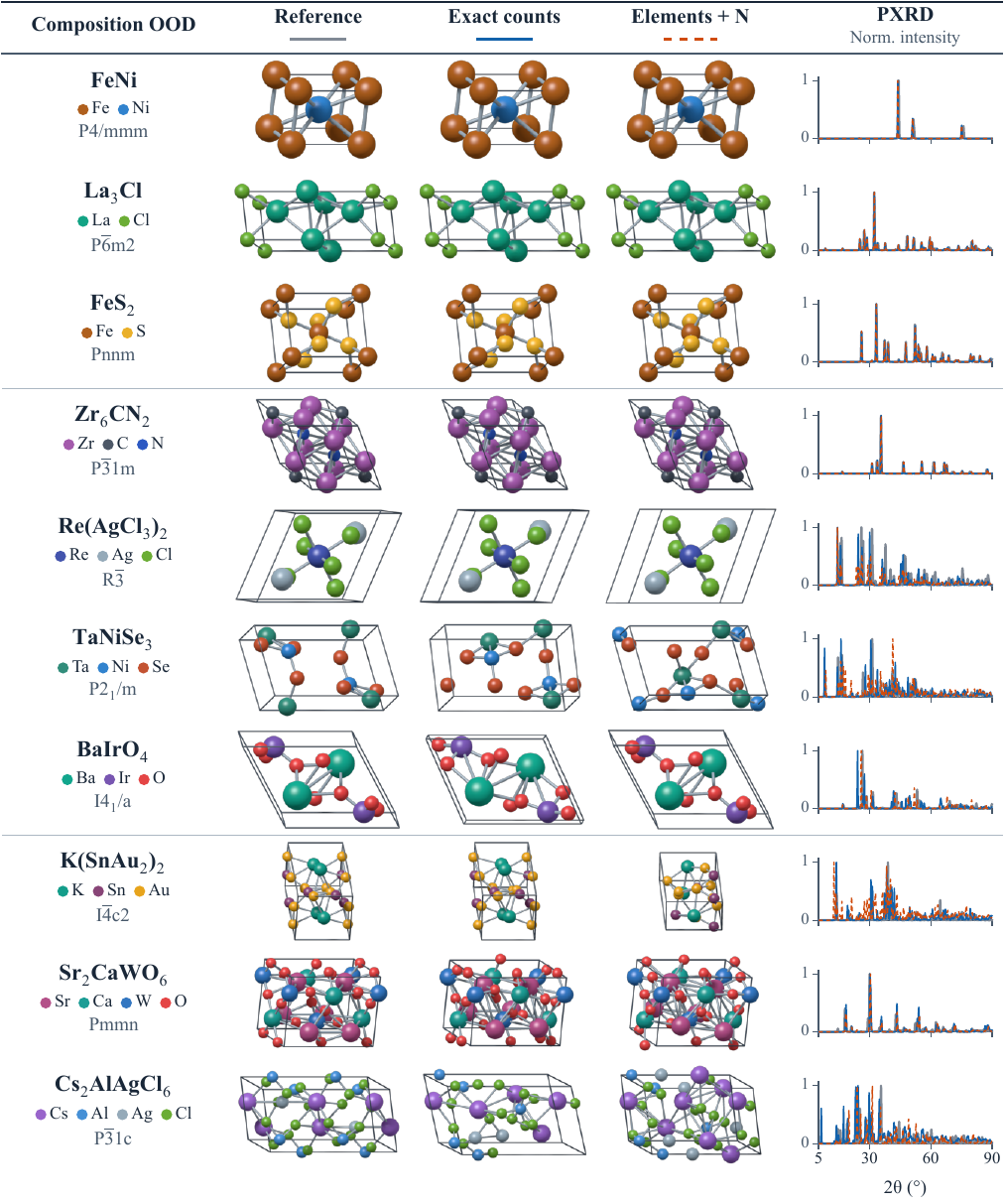}
    \caption{\textbf{Composition OOD.} The reduced formulas are absent from training. For $\mathrm{FeS_2}$ and $\mathrm{Zr_6CN_2}$, both predictions reproduce the main reflections and several weaker peaks.}
    \label{fig:case-composition}
\end{figure}

Figures~\ref{fig:case-pair}--\ref{fig:case-composition} show predictions for unseen composition--prototype pairs, structural prototypes, and reduced formulas, respectively.
For $\mathrm{ScF_3}$ on Pair OOD and $\mathrm{FeNi}$ on Composition OOD, the main reflections align under both inputs. For $\mathrm{KMnCl_3}$ and $\mathrm{TaNiSe_3}$, the two predictions differ in both cell geometry and peak positions.

%%%%%%%%%%%%%%%%%%%%%%%%%%%%%%%%%%%%%%%%%%%%%%%%%%%%%%%%%%%%%%%%%%%%%%%%%%%%%%%
%%%%%%%%%%%%%%%%%%%%%%%%%%%%%%%%%%%%%%%%%%%%%%%%%%%%%%%%%%%%%%%%%%%%%%%%%%%%%%%

\end{document}